\documentclass[11pt]{article}
\usepackage[margin=1in]{geometry}
\usepackage{natbib}

\usepackage{xcolor}

\IfFileExists{arxiv/arxiv.tex}{%
  \def\paperroot{arxiv/}%
}{%
  \def\paperroot{}%
}
\IfFileExists{\paperroot reference.bib}{%
  \edef\paperbibliography{\paperroot reference}%
}{%
  \let\paperbibliography\revisionbib
}
\newcommand{\paperbibstyle}{plainnat}
\usepackage{textcomp}

\usepackage{amsmath,amsfonts,amssymb}
\usepackage{booktabs,graphicx,float}
\usepackage{placeins}
\usepackage{algorithm,algpseudocode}
\usepackage{xcolor}
\usepackage{listings}
\usepackage{hyperref}
\usepackage{url}
\definecolor{citationblue}{HTML}{2680FF}
\hypersetup{pdfborder={0 0 0},citebordercolor=citationblue}
\makeatletter
\let\originalnatlinkstart\hyper@natlinkstart
\let\originalnatlinkend\hyper@natlinkend
\renewcommand{\hyper@natlinkstart}[1]{%
  \begingroup\hypersetup{pdfborder={0 0 1}}\originalnatlinkstart{#1}}
\renewcommand{\hyper@natlinkend}{\originalnatlinkend\endgroup}
\AtBeginDocument{%
  \let\originaloutputpage\@outputpage
  \def\@outputpage{%
    \setbox\@outputbox\vbox{\vbox{\box\@outputbox}}%
    \originaloutputpage}}
\makeatother
\lstdefinestyle{experimentprompt}{
  basicstyle=\normalsize\ttfamily,
  columns=fullflexible,
  keepspaces=true,
  breaklines=true,
  breakatwhitespace=false,
  showstringspaces=false,
  frame=single,
  rulecolor=\color{black!25},
  backgroundcolor=\color{black!2},
  framesep=5pt,
  xleftmargin=6pt,
  xrightmargin=6pt,
  aboveskip=\medskipamount,
  belowskip=\medskipamount
}

\title{Aligning Human and Machine Skills for Continual Learning}
\author{%
  Qishuo Yin\thanks{Equal contribution.}\quad
  Yikai Wu\footnotemark[1]\quad
  Nicholas Roberts\quad
  Abhishek Panigrahi\quad Sanjeev Arora\\[1.1em]
  \normalsize Princeton University\\[0.2em]
  \small\texttt{\{qy1448, yw1361, nick11roberts, ap34, arora\}@princeton.edu}%
}
\date{}

\begin{document}
% !TeX root = ../arxiv.tex
\maketitle
% !TeX root = ../arxiv.tex
\begin{abstract}
Humans describe learning in terms of named skills that can be used in combination, while language models learn through high-dimensional parameter updates. Can a solution's loss gradient reveal which skills it uses and help preserve them during later training? We introduce Gradient Skill Decomposition (GSD), a framework for aligning human-defined skills with directions in model parameter space. At a fixed checkpoint, GSD compresses per-example gradients layer by layer, aligns the resulting factors with skill annotations, and maps the learned skill directions back to the parameters used for fine-tuning. On held-out math solutions, mean Jaccard overlap between predicted and annotated skill sets ranges from 64.2\% to 87.1\% across SmolLM3-3B, Qwen3.5-2B, and MiniCPM5-1B. With a coding-specific skill vocabulary, the same procedure achieves 92.3\% mean overlap on MiniCPM5-1B. During continual learning, GSD constrains fine-tuning updates along selected skill directions. Without replay, GSD improves math retention over standard LoRA in all 18 independent model--task settings, with broadly comparable performance on the new tasks. After six successive tasks on MiniCPM5-1B, a fixed math skill basis improves final math accuracy over standard LoRA by 12.5 and 18.0 percentage points in the two task orders. A coding-specific basis also improves final coding accuracy in both orders. Once constructed, the basis can be reused with the same number of adaptation tokens as standard LoRA and only small increases in training time and peak memory. In targeted experiments in both domains, protecting a named skill direction could concentrate retention gains on problems that used that skill. 
\end{abstract}

% !TeX root = ../arxiv.tex
\section{Introduction}
\label{sec:intro}
A worked algebra solution may use both factoring and symmetry. A reader can identify those skills from the steps of the solution. At a fixed model checkpoint, the same solution induces a gradient that describes how its prediction loss would change with the trainable parameters. Can we recover the combination of skills used in the solution from that gradient alone? We call this correspondence between a human-interpretable skill vocabulary and the geometry of model updates \emph{human--machine skill alignment}.

\begin{figure*}[t]
\centering
  \includegraphics[width=\textwidth]{\paperroot 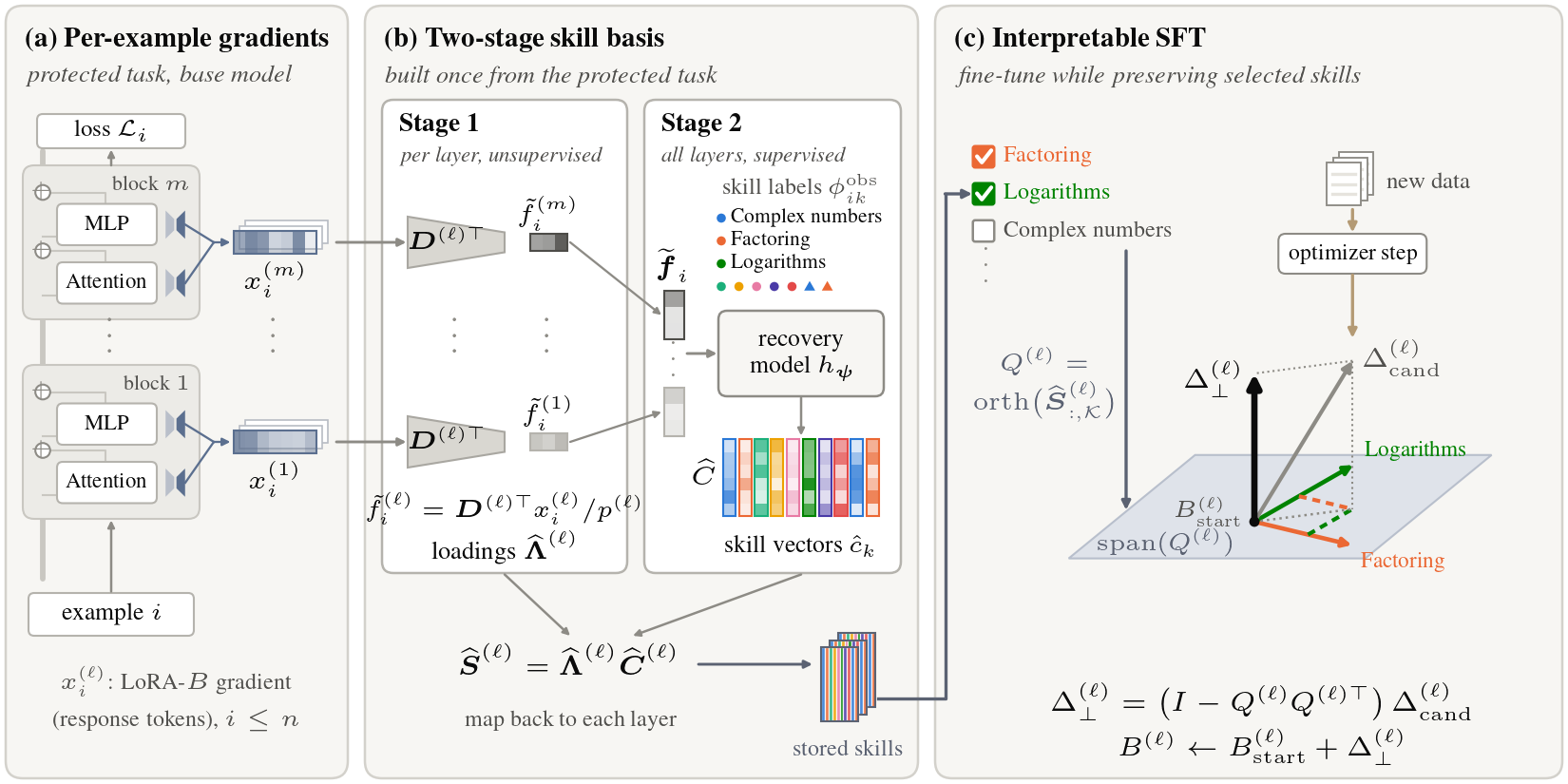}
\caption{Gradient Skill Decomposition for skill prediction and protection during fine-tuning. (a) \emph{Per-example gradients.} For each protected example, we condition the pretrained model on the prompt and compute its mean next-token loss over the reference response. In each layer $\ell$, we flatten the gradient of this loss with respect to the LoRA-$B$ parameters to obtain the example's gradient signature $\boldsymbol{x}_i^{(\ell)}$.
(b) \emph{Two-stage skill basis.} Layer-wise factor estimation compresses these signatures, and a supervised multilabel predictor aligns the concatenated factors with named skills. We map the resulting directions back to each layer.
(c) \emph{Interpretable SFT.} We select the skills to protect and orthonormalize their directions in each layer. The panel illustrates the projection schematically. After each optimizer step, we remove the component of the cumulative parameter change in the span of that basis.} 
\label{fig:gsd-overview}
\end{figure*}

This question extends interpretability from model behavior to model change. Concept-based methods already relate internal representations or predictions to human-understandable concepts \citep{braun2025interpretabilityparameterspaceminimizing, bushnaq2025stochasticparameterdecomposition}. Continual learning gives us a way to test the practical significance of this distinction. If a direction in parameter space helps identify a skill across different problems, does constraining updates along that direction help the model retain its ability to use the skill on new problems?

However, using alignment for continual learning requires more than predicting skill labels before continued training. The representation must separate the contributions of overlapping skills even though their gradient signatures are high-dimensional and distributed across layers. It must then map each skill back to the coordinates used for optimization, so that a chosen set of skills defines a protected subspace and subsequent updates can be stripped of their components within it. Raw gradients do not clearly expose this structure, while a single averaged direction collapses the distinctions needed to protect skills in examples with multiple labels.

These representational and optimization requirements fall between two lines of existing work. Concept-based methods primarily interpret activations or predictions, whereas continual-learning methods protect examples, tasks, or model-defined subspaces \citep{pmlr-v108-farajtabar20a, saha2021gradient}. This separation leaves open how to construct a protected update space from a human skill vocabulary.

We introduce \emph{Gradient Skill Decomposition} (GSD) to connect these two uses of a skill vocabulary. GSD learns a compact representation of per-example gradients in each layer, combines those representations to predict named skills, and maps the resulting skill directions back to the parameters used for fine-tuning. This framework supports two contributions.

\begin{itemize}
  \item \textbf{Per-example gradients predict human-interpretable skill sets.}
  Given the gradient that a held-out solution induces in a pretrained model, GSD predicts which combination of skills the solution uses. We measure agreement with the annotated skill set by Jaccard overlap, which penalizes both missed and spurious predictions.
  Mean overlap ranges from $64.2\%$ to $87.1\%$ across three LLMs on math solutions.
  Applying the same procedure to coding examples yields $92.3\%$ mean overlap on MiniCPM5-1B.
  These results give an example-level interpretation of model updates. A gradient can be read in terms of the human-interpretable skills exercised by the solution that produced it.

  \item \textbf{Skill-guided continual learning.}
  The learned directions let us specify by name which skills to protect during subsequent fine-tuning. In targeted experiments in both domains, protecting a selected skill direction could concentrate retention gains on problems that used that skill. For example, after HellaSwag fine-tuning, protecting the Systems of Equations direction improved accuracy over standard LoRA by $5.9$ percentage points on problems using that skill, while accuracy on the remaining problems fell by $2.7$ points.
  Protecting the full math skill basis without replay improves retention over standard LoRA in all $18$ independent model--task settings, with broadly comparable performance on the new tasks. The math basis also improves retention on independently sourced problems.
  Reusing a fixed basis across six successive tasks improves final math accuracy over standard LoRA by $12.5$--$18.0$ percentage points across two task orders on MiniCPM5-1B. A coding-specific basis likewise improves final coding accuracy in both orders. Once constructed, the math basis can be reused across tasks with the same adaptation-token budget as standard LoRA.
\end{itemize}

% !TeX root = ../arxiv.tex
\section{Problem Setup}
\label{sec:problem-setup}
We study a pretrained language model and a collection of prompt--response pairs annotated with the skills used in each response. We assess human--machine skill alignment by testing whether the gradient of a held-out response's loss predicts its annotated skills. We then ask whether restricting updates along directions associated with selected skills helps the model retain those skills as it learns new tasks.

\paragraph{Annotated examples and their gradients.}
A \emph{protected example} is a reference prompt--response pair illustrating skills we may wish to retain.
Let $(u_i, v_i, \boldsymbol{\phi}_i^{\mathrm{obs}})$ be a protected example, where $u_i$ is the prompt, $v_i$ is the target response, and $\boldsymbol{\phi}_i^{\mathrm{obs}} \in \{0,1\}^{q}$ is the observed multi-hot skill label.
Its $k$th entry, $\phi_{ik}^{\mathrm{obs}}$, is one if response $v_i$ uses skill $k$ and zero otherwise.

We extract the gradient for example $i$ at the original pretrained checkpoint $\boldsymbol{\theta}_0$. The model receives the complete prompt--response sequence. We average the language-modeling loss over the response positions $R_i$,
\begin{align}
  \mathcal{L}_i(\boldsymbol{\theta}_0) = -\frac{1}{|R_i|}\sum_{t \in R_i} \log p_{\boldsymbol{\theta}_0} \! \left(v_{i, t} \mid u_i, v_{i, <t} \right),
  \label{eq:response-loss}
\end{align}
where $v_{i,<t}$ denotes the response tokens preceding position $t$. Thus, the prompt conditions every prediction while contributing no tokens directly to the loss.
Even when $v_i$ uses several skills, differentiating this loss gives a single gradient per layer. 

\paragraph{Gradients in a common update space.}
Before extracting gradients or fine-tuning the model, we freeze the pretrained weights and add low-rank adapters to selected weight matrices, following the widely used LoRA parameterization~\citep{hu2022lora}. Standard LoRA trains only the two adapter factors, reducing the computation needed for weight gradients and the memory needed for optimizer states. Computing each reference gradient in these adapter coordinates also reduces the cost of storing and comparing gradients across examples. For the $j$th selected weight matrix in layer $\ell$, write $\boldsymbol{W}_j^{(\ell)} = \boldsymbol{W}_{0,j}^{(\ell)} + \Delta\boldsymbol{W}_j^{(\ell)}$, with $\Delta\boldsymbol{W}_j^{(\ell)} = \boldsymbol{B}_j^{(\ell)}\boldsymbol{A}_j^{(\ell)}$. In our setup, we also freeze the right factor $\boldsymbol{A}_j^{(\ell)}$ and initialize the trainable left factor $\boldsymbol{B}_j^{(\ell)} = 0$, so the model remains at $\boldsymbol{\theta}_0$ for any choice of the right factor.

With $\boldsymbol A$ fixed, every weight change has the form $\delta\boldsymbol W=\delta\boldsymbol B\boldsymbol A$. The gradient with respect to $\boldsymbol B$ therefore measures the first-order sensitivity of the response loss to the updates available during fine-tuning. Let $\boldsymbol B^{(\ell)}$ collect the left factors in layer $\ell$ in a fixed order. The \emph{gradient signature} of example $i$ in this layer is
\[
  \boldsymbol{x}_i^{(\ell)} =
    \operatorname{vec}\!\left(\nabla_{\boldsymbol B^{(\ell)}}
      \mathcal L_i(\boldsymbol\theta_0)\right)
    \in\mathbb R^{p^{(\ell)}},
\]
where $p^{(\ell)}$ is the number of scalar parameters in $\boldsymbol{B}^{(\ell)}$.
We compute each signature without taking an optimizer step. Reusing the same right factors across reference examples and subsequent fine-tuning keeps the learned directions in the coordinates where we constrain updates. 

\paragraph{Skill prediction and protection.}
We train a predictor to recover skill labels from the signatures $\boldsymbol{x}_i^{(\ell)}$ across layers. For each held-out example, we compare its predicted skill vector $\widehat{\boldsymbol{\phi}}_i$ with its annotation $\boldsymbol{\phi}_i^{\mathrm{obs}}$. GSD derives a direction for each named skill from this predictor and maps it back to each layer's LoRA coordinates (Figure~\ref{fig:gsd-overview}).

For continual learning, we choose a set of skills $\mathcal K\subseteq\{1,\ldots,q\}$ to protect. For example, a response may use both factoring and symmetry even if we choose to protect only factoring.
The directions for skills in $\mathcal K$ span the protected subspace in each layer. During fine-tuning, we keep this subspace fixed across tasks and constrain parameter changes to be orthogonal to it. We evaluate retention on problems that use the selected skills alongside performance on the new tasks. 

% !TeX root = ../arxiv.tex
\section{Gradient Skill Decomposition (GSD)}
\label{sec:method}
GSD uses the layer-wise per-example gradient representations $\boldsymbol{x}_i^{(\ell)}$ defined above to recover skill labels and construct explicit skill directions. Stage~1 estimates a low-dimensional gradient subspace independently for each layer (Section~\ref{subsec:stage1}). Stage~2 maps the resulting coordinates to the observed multi-hot labels $\boldsymbol{\phi}_i^{\mathrm{obs}}$ and derives one direction for each skill from the trained predictor (Section~\ref{subsec:stage2-mlp}). These directions are later mapped back to the same LoRA-$B$ coordinates for continual-learning intervention (Section~\ref{sec:continual-learning}). Algorithm~\ref{alg:skill-prediction} summarizes fitting and prediction; estimation details appear in Appendix~\ref{sec:implementation-details}.

\subsection{Stage 1: Layer-wise Skill Subspace Estimation}
\label{subsec:stage1}
We estimate the shared structure one layer at a time and then aggregate---the distributed-eigenspace strategy of \citet{Fan_2019}. For $n$ protected training examples, we stack the layer-$\ell$ gradient vectors row-wise as $\boldsymbol{X}^{(\ell)} = [\boldsymbol{x}_1^{(\ell)}, \ldots, \boldsymbol{x}_n^{(\ell)}]^\top \in \mathbb{R}^{n \times p^{(\ell)}}$ and posit the working factor model $\boldsymbol{X}^{(\ell)} = \boldsymbol{F}^{(\ell)} \boldsymbol{\Lambda}^{(\ell) \top} + \boldsymbol{U}^{(\ell)}$. Here $\boldsymbol{F}^{(\ell)} \in \mathbb{R}^{n \times \bar r^{(\ell)}}$ and $\boldsymbol{\Lambda}^{(\ell)} \in \mathbb{R}^{p^{(\ell)} \times \bar r^{(\ell)}}$ denote the layer factors and GSD loadings, respectively; $\boldsymbol{U}^{(\ell)}$ is the residual that is unrelated to the LoRA factors $\boldsymbol{A}_j^{(\ell)}$ and $\boldsymbol{B}_j^{(\ell)}$. For each layer, we construct a diversified projection $\boldsymbol{D}^{(\ell)} \in \mathbb{R}^{p^{(\ell)} \times \bar r^{(\ell)}}$ from the leading $\bar r^{(\ell)}$ eigenvectors of its sample covariance \citep{fan2022diversifiedprojections, fan2024factoraugmentednetworks}. The surrogate coordinates are $\widetilde{\boldsymbol{f}}_i^{(\ell)} = \frac{1}{p^{(\ell)}} \, \boldsymbol{D}^{(\ell) \top} \boldsymbol{x}_i^{(\ell)}$. The training projection $\boldsymbol{D}^{(\ell)}$ remains fixed when constructing validation and test coordinates, where the construction of $\boldsymbol{D}^{(\ell)}$ and its regularity conditions are given in Appendix~\ref{sec:implementation-details}. Concatenating across the $m$ layers gives the factor vector $\widetilde{\boldsymbol{f}}_i = [\widetilde{\boldsymbol{f}}_i^{(1)}; \dots; \widetilde{\boldsymbol{f}}_i^{(m)}] \in \mathbb{R}^{r}$, where $r = \sum_{\ell = 1}^{m} \bar r^{(\ell)}$; stacking these vectors row-wise gives $\widetilde{\boldsymbol{F}} \in \mathbb{R}^{n \times r}$. This stage is unsupervised and parallel over layers. We will use this dimension-reduced factor $\widetilde{\boldsymbol{f}}_i$ to serve as a compressed gradient update matrix analog with low dimensionality to proceed with the next stage for skill recovery learning. 

\subsection{Stage 2: MLP-Based Skill Recovery}
\label{subsec:stage2-mlp}
We train a two-layer multilabel MLP to map the Stage-1 coordinates $\widetilde{\boldsymbol{f}}_i \in \mathbb{R}^{r}$ to the observed skill labels $\boldsymbol{\phi}_i^{\mathrm{obs}} \in \{0, 1\}^{q}$. Feature standardization is fitted on training factors and included in $h_{\boldsymbol{\psi}}: \mathbb{R}^{r} \rightarrow \mathbb{R}^{q}$. The skill logits and probabilities are 
\begin{align*}
  \boldsymbol{z}_i = h_{\boldsymbol{\psi}}(\widetilde{\boldsymbol{f}}_i),
  \qquad
  \boldsymbol{\pi}_i = \sigma(\boldsymbol{z}_i),
\end{align*}
where $\sigma$ is the elementwise sigmoid. We train with class-balanced binary cross-entropy, select the checkpoint by validation loss, and select per-skill thresholds $\tau_k$ by validation sample Jaccard. The predicted multi-hot label $\widehat{\boldsymbol{\phi}}_i \in \{0, 1\}^{q}$ has entries $\widehat{\phi}_{ik} = \mathbf{1} \{\pi_{ik} \geq \tau_k\}$. The oracle diagnostic instead selects the known number of active skills with the largest probabilities. We approximate the direction of skill $k$ by averaging its logit gradient over positive training examples:
\begin{align*}
  \widehat{\boldsymbol{c}}_k = \frac{1}{n_k^+} \sum_{i:\phi_{ik}^{\mathrm{obs}} = 1} \nabla_{\widetilde{\boldsymbol{f}}_i}z_{ik},
  \qquad
  \widehat{\boldsymbol{C}} = [\widehat{\boldsymbol{c}}_1,\ldots, \widehat{\boldsymbol{c}}_q] \in \mathbb{R}^{r \times q},
\end{align*}
where $n_k^+$ is the number of positive training examples for skill $k$. The derivative includes the standardization map, so each direction is expressed in raw factor coordinates. Because $\widetilde{\boldsymbol{f}}_i$ concatenates layer-wise coordinates, we partition each skill direction conformably as $\widehat{\boldsymbol{c}}_k = [\widehat{\boldsymbol{c}}_k^{(1)}; \dots; \widehat{\boldsymbol{c}}_k^{(m)}]$. Its image in the LoRA-$B$ gradient coordinates of layer $\ell$ is $\widehat{\boldsymbol{s}}_k^{(\ell)} = \widehat{\boldsymbol{\Lambda}}^{(\ell)} \widehat{\boldsymbol{c}}_k^{(\ell)}$. Each $\widehat{\boldsymbol{s}}_k^{(\ell)}$ is shared across examples and indexed by the named skill $k$.

\subsection{Skill-Orthogonal Supervised Fine-Tuning}
\label{subsec:sft}
The recovered skill directions define a control surface for supervised fine-tuning. Let $\widehat{\boldsymbol{C}}^{(\ell)} \in \mathbb{R}^{\bar r^{(\ell)} \times q}$ be the row block of $\widehat{\boldsymbol{C}}$ associated with layer $\ell$. We collect the mapped directions for that layer as
\begin{align*}
  \widehat{\boldsymbol{S}}^{(\ell)}
  = \widehat{\boldsymbol{\Lambda}}^{(\ell)}
    \widehat{\boldsymbol{C}}^{(\ell)}
  = [\widehat{\boldsymbol{s}}_1^{(\ell)}, \dots,
     \widehat{\boldsymbol{s}}_q^{(\ell)}]
  \in \mathbb{R}^{p^{(\ell)} \times q}.
\end{align*}
For the selected columns $\widehat{\boldsymbol S} = \widehat{\boldsymbol S}^{(\ell)}_{:,\mathcal K}$, let $\rho_\ell = \operatorname{rank}(\widehat{\boldsymbol S}) \le q$. We obtain an orthonormal basis $\boldsymbol{Q}^{(\ell)} \in \mathbb{R}^{p^{(\ell)} \times \rho_\ell}$ for this column space, which is the protected subspace in the layer-wise LoRA-$B$ coordinates of $\boldsymbol{x}_i^{(\ell)}$. After each optimizer step, let $\boldsymbol\Delta^{(\ell)} = \operatorname{vec}\!\left( \boldsymbol B_{\mathrm{cand}}^{(\ell)} - \boldsymbol B_{\mathrm{start}}^{(\ell)} \right)$ be the cumulative LoRA-$B$ parameter change from its fixed value at the beginning of the current task. Its component orthogonal to the protected subspace is
\[
  \boldsymbol\Delta_{\perp}^{(\ell)}
  =
  (\boldsymbol I-\boldsymbol P_{\hat S})
  \boldsymbol\Delta^{(\ell)},
  \qquad
  \boldsymbol P_{\hat S}
  =
  \widehat{\boldsymbol S}
  (\widehat{\boldsymbol S}^{\top}\widehat{\boldsymbol S})^{-1}
  \widehat{\boldsymbol S}^{\top}
  =
  \boldsymbol Q^{(\ell)}(\boldsymbol Q^{(\ell)})^\top,
\]
where the inverse form assumes linearly independent columns of $\widehat{\boldsymbol S}$; in the implementation, $\boldsymbol Q^{(\ell)}$ is obtained as an orthonormal basis. The projected change is then written back relative to the fixed task anchor $\operatorname{vec}(\boldsymbol B^{(\ell)}) \leftarrow \operatorname{vec}(\boldsymbol B_{\mathrm{start}}^{(\ell)}) + \boldsymbol\Delta_{\perp}^{(\ell)}$ up to numerical precision.

This intervention tests whether the recovered skill vectors are not only predictive, but also writable. If forgetting occurs through movement along these directions, removing that component from the cumulative adapter change should preserve the old skill while still allowing learning through the remaining LoRA-$B$ directions. These learned skill vectors may also support adaptation to adjacent or new skills, consistent with the robustness results of \cite{fan2025robust}. Algorithm~\ref{alg:skill-projection} applies this projection after each optimizer step to the adapter change since the task began, with optional replay. Appendix~\ref{sec:cl-protocol} gives the implementation and evaluation protocol.

% !TeX root = ../arxiv.tex
\section{Experimental setup and main results}
\label{sec:experimental-setup}
Using the datasets in Section~\ref{subsec:experimental-setup}, we test whether gradients reveal the skills used in held-out solutions and whether protecting the learned directions preserves those skills as the model learns new tasks. On math, predicted and annotated skill sets have a mean Jaccard overlap of $64.2$--$87.1\%$ across three models (Section~\ref{subsec:skill-prediction}). Without replay, GSD improves math retention over standard LoRA in all 18 independent model--task settings, with broadly comparable new-task performance (Section~\ref{sec:continual-learning}). On MiniCPM5-1B, a fixed math basis also improves final retention over standard LoRA in two six-task orders (Appendix~\ref{app:sequential-cl}). Extending the same tests to coding yields $92.3\%$ mean Jaccard and higher final coding accuracy than standard LoRA in both orders (Section~\ref{sec:coding-extension}). Ablations in both domains show that protecting a named skill can concentrate gains on problems that use it (Appendix~\ref{sec:skill-targeted-ablation}).

\subsection{Experimental setup}

\label{subsec:experimental-setup}
We use labeled math and coding problems to learn skill directions, then fine-tune on six separate tasks. This design lets us measure both how much performance the model retains on held-out problems and how well it learns each new task.

\paragraph{Protected datasets and construction.}
We construct Math Gen, a synthetic algebra dataset of 22,232 questions covering 10 skills.
Following the skill-labeling and semantic-grouping approach of \citet{NEURIPS2024_2318d75a}, Gemini 3.1 Pro annotates problems from the original MATH dataset~\citep{hendrycksmath2021} and groups similar skill labels into a consolidated vocabulary. We use Qwen3.5-27B~\citep{qwen3.5} to generate the problems and worked solutions. We extend the same construction pipeline to Generated Coding-10Skills (semantic-v2), a dataset of $27{,}337$ Python function problems covering 10 skills derived from MBPP. Qwen3.8-27B \citep{qwen38} generates problems, reference programs, and executable tests. This extension tests generalization beyond our primary mathematical study. In both domains, prompts specify one to three target skills and require reference solutions that use all designated skills. Each question's target skills define its multi-hot label, and its saved solution supplies the completion used for gradient extraction and protected-task replay. We use fixed, stratified training, validation, and test splits of approximately 70/10/20\% across all models and methods. Validation and deduplication are tailored to each domain. Appendices~\ref{app:mathgen-construction} and~\ref{app:coding-data} detail skill selection, generation settings, filtering, and split construction. A blinded audit confirms that most sampled Math Gen solutions use all the requested skills (Appendix~\ref{app:mathgen-skill-audit}).

\paragraph{Continual-learning datasets.}
The six fine-tuning tasks span reasoning, reading comprehension, and instruction following. These include FinQA~\citep{chen-etal-2021-finqa} for financial reasoning, GPQA~\citep{rein2024gpqa} for scientific question answering, SQuAD~\citep{rajpurkar-etal-2016-squad} for reading comprehension, HellaSwag~\citep{zellers-etal-2019-hellaswag} for commonsense completion, and LIMA~\citep{NEURIPS2023_ac662d74} and UltraChat~\citep{ding-etal-2023-enhancing} for instruction and dialogue learning. Protected-task scores measure skill preservation; continual task scores assess adaptation, with base-model references providing pre-SFT context. Final all-task scores in the coding sequences also evaluate earlier continual tasks after later training. Appendix~\ref{sec:sft-datasets} gives the task partitions and metrics.

\subsection{Skill Prediction using GSD}
\label{subsec:skill-prediction}
\begin{figure}[H]
\centering
  \includegraphics[width=0.98\linewidth]{\paperroot 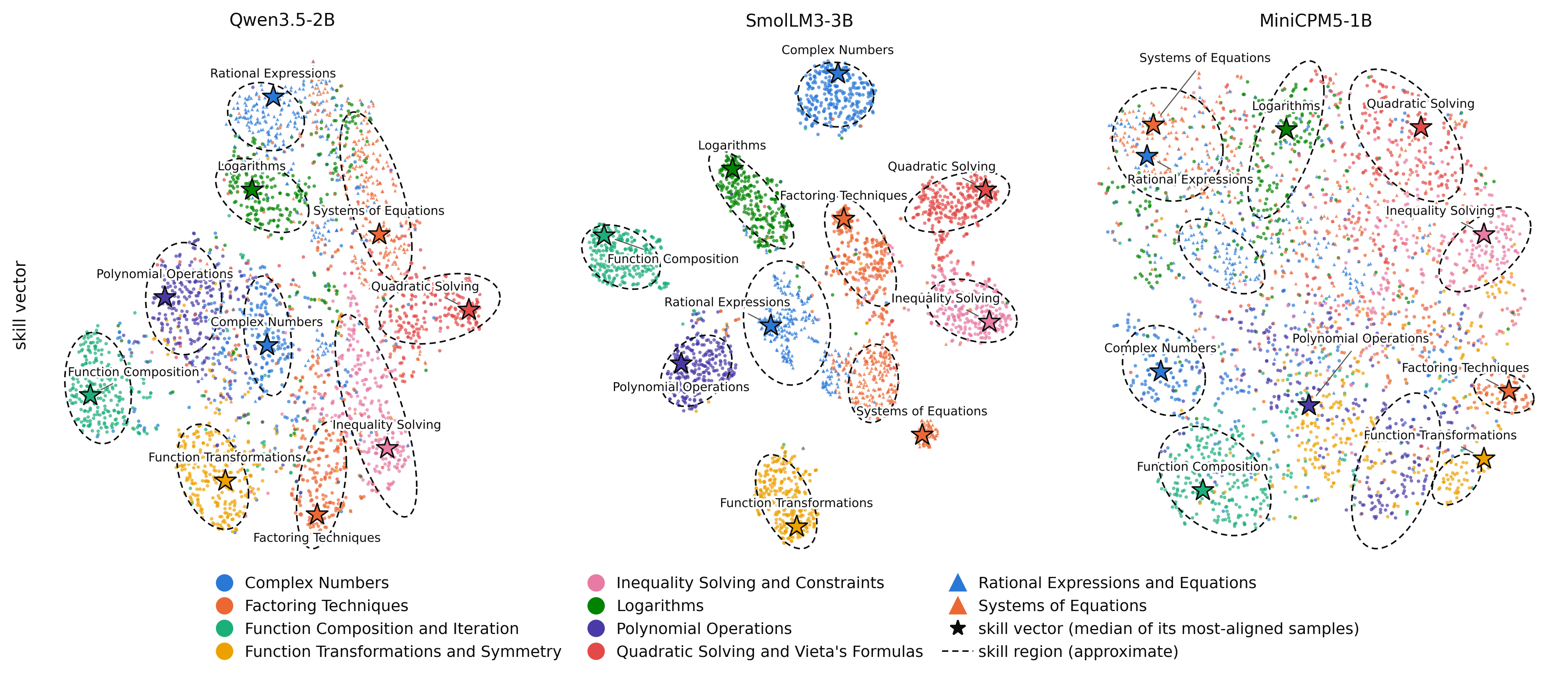}
\caption{Two-dimensional t-SNE visualizations of matched Math Gen examples in the learned skill-aligned representation. Columns show Qwen3.5-2B, SmolLM3-3B, and MiniCPM5-1B; colors and markers denote annotated skills. Stars mark the locations of skill directions estimated from their most-aligned examples, and dashed contours serve only as visual guides. Axes are local to each panel. The same examples overlap more in the raw-gradient embeddings (Appendix Figure~\ref{fig:raw-gradient-geometry}).}
\label{fig:skill-aligned-geometry}
\end{figure}

We test whether the gradient of a held-out Math Gen solution reveals which skills the solution uses. Across all three models, GSD predicts the annotated skills from these gradients (Table~\ref{tab:skill-prediction}), and they share a skill tend to cluster in the learned representation (Figure~\ref{fig:skill-aligned-geometry}).

We evaluate MiniCPM5-1B~\citep{minicpmteam2025minicpm4ultraefficientllmsend}, SmolLM3-3B~\citep{bakouch2025smollm3}, and Qwen3.5-2B~\citep{qwen3.5}. We extract gradients from each model's original checkpoint without prior fine-tuning on Math Gen. We use LoRA~\citep{hu2022lora} for adaptation, keeping the pretrained weights and LoRA-A matrices frozen and updating only LoRA-B. Skill directions are constructed separately for each model using Math Gen gradients in the same LoRA coordinates used for continual learning.

Following Section~\ref{sec:method}, we compute per-example gradients of the saved reference solution's negative log-likelihood with respect to LoRA-B, masking prompt tokens from the loss. The gradient representation, feature standardization, and MLP recovery model are fitted using training data only. We select the MLP checkpoint by validation loss and choose non-oracle per-skill thresholds by validation sample Jaccard. All fitted components and thresholds remain fixed during test evaluation.

\begin{table}[H]
\setlength{\tabcolsep}{4pt}
\caption{Skill prediction (\%) on 4,446 Math Gen test questions. The precision, recall, and Jaccard metrics use validation-selected thresholds. Jaccard averages the intersection-over-union of predicted and annotated skill sets; Oracle J. selects the highest-scoring skills using the true label count and serves only as a diagnostic.}
\label{tab:skill-prediction}
\begin{center}
\begin{tabular}{lrrrr}
\toprule
Model & Precision & Recall & Jaccard & Oracle J. \\
\midrule
MiniCPM5-1B
& 71.4 & 77.9 & 64.2 & 74.1 \\
SmolLM3-3B
& 91.5 & 93.2
& 87.1 & 94.1 \\
Qwen3.5-2B
& 82.3 & 84.5 & 75.0 & 84.6 \\
\bottomrule
\end{tabular}
\end{center}
\end{table}

\paragraph{Skill recovery.}
SmolLM3-3B leads on both precision ($91.5\%$) and recall ($93.2\%$), recovering most annotated skills with few spurious predictions (Table~\ref{tab:skill-prediction}). In the MiniCPM5-1B factor-dimension study, retaining more factors per layer improves held-out skill prediction (Appendix~\ref{app:factor-dimension-ablation}).

\paragraph{Geometry of the aligned representation.}
We visualize matched Math Gen examples to examine how GSD organizes their gradients. Examples sharing a skill cluster around the corresponding skill direction in the embedding (Figure~\ref{fig:skill-aligned-geometry}).
The corresponding raw-gradient embeddings are substantially more mixed (Appendix Figure~\ref{fig:raw-gradient-geometry}), providing qualitative evidence that GSD organizes gradient variation around the annotated skill vocabulary. Appendix~\ref{app:layer-analysis} shows that the recovered directions span multiple layers, with the largest shares in the upper layers.

\subsection{Skill Protection for Continual Learning}
\label{sec:continual-learning}
We test whether protecting all ten math skills helps the model retain them as it learns each new task. Without replay, GSD retains higher math accuracy than standard LoRA in every independent run, with broadly comparable continual task performance (Tables~\ref{tab:cl-independent} and~\ref{tab:cl-new-task}).

\paragraph{Protocol and baselines.}
To compare ways of protecting math skills under the same training conditions, we start each independent run from the original checkpoint and train for one epoch. The protected subspace is estimated using Math Gen training gradients and frozen before continual task training. \textbf{Vanilla} uses standard LoRA fine-tuning. \textbf{Mean-Grad} uses one normalized mean Math Gen training-gradient direction per layer. \textbf{Replay} mixes Math Gen training completions with continual task data at a protected-to-continual completion-token ratio of $0.20$, with token-proportional loss. Our two variants are \textbf{Ours}, which removes the protected-subspace component of the cumulative LoRA-$B$ parameter change relative to the stage's starting adapter after each optimizer step; and \textbf{Replay+Ours}, which applies the same skill projection with the replay mixture defined above. All methods keep LoRA-$A$ frozen. Appendices~\ref{sec:sft-datasets} and~\ref{sec:cl-protocol} provide the task metrics and training details. The compute comparison shows that the basis is built once and reused across tasks with the same adaptation-token budget as Vanilla (Appendix~\ref{app:compute-comparison}).

\paragraph{Independent continual learning.}
For each model, one of our two variants achieves the highest six-task average Math Gen accuracy among the five compared methods (Table~\ref{tab:cl-independent}). Ours improves over Vanilla in all $18$ model--task settings, with average gains of $4.5$, $2.7$, and $6.0$ percentage points for MiniCPM5-1B, SmolLM3-3B, and Qwen3.5-2B, respectively. It also exceeds Mean-Grad and Replay on the six-task average within each model. Protecting one math skill at a time shows that retention gains can concentrate on questions that use the chosen skill (Appendix~\ref{app:math-targeted-protection}). On MiniCPM5-1B, the full GSD basis gives higher mean math retention than the PCA and random bases tested (Appendix~\ref{sec:skill-basis-ablation}).

Our method can further improve retention in settings where Replay already helps. For MiniCPM5-1B on FinQA, Replay raises Math Gen accuracy from Vanilla's $29.2\%$ to $32.4\%$, and Replay+Ours raises it further to $34.4\%$. For Qwen3.5-2B on LIMA, the corresponding accuracies are $24.6\%$, $38.8\%$, and $56.2\%$. Averaged over the six continual tasks, Replay+Ours improves over Replay by $3.0$, $1.7$, and $10.5$ points for MiniCPM5-1B, SmolLM3-3B, and Qwen3.5-2B, respectively. On the new tasks, GSD performs comparably to standard SFT and improves reading comprehension and dialogue modeling over the base models (Appendix~\ref{app:continuation-performance}, Tables~\ref{tab:cl-base-reference} and~\ref{tab:cl-new-task}). Across two six-task sequences, the same fixed basis improves math retention while maintaining new-task performance close to standard SFT immediately after each stage (Appendix~\ref{app:sequential-cl}, Figure~\ref{fig:cl-sequential}). The Math Gen basis also improves retention over Vanilla on independently sourced MATH algebra problems after both fine-tuning tasks tested (Appendix~\ref{app:original-math-retention}).

\begin{table}[t]
\setlength{\tabcolsep}{6pt}
\caption{Math Gen retention after independent continual task fine-tuning. Entries are boxed-answer accuracy (\%) on the final test panel; higher is better. Each task starts from the original checkpoint. ``Six-task average'' reports equally weighted accuracy across the six independent fine-tuning tasks. ``Mean-Grad'' denotes the mean-gradient projection baseline. ``Ours'' and ``Replay+Ours'' are the two variants of our method, using skill projection without and with replay, respectively. Base accuracies are $40.8\%$ for MiniCPM5-1B, $47.6\%$ for SmolLM3-3B, and $62.2\%$ for Qwen3.5-2B. MiniCPM5-1B and SmolLM3-3B use sampled decoding and Math-Verify; the reported Qwen3.5-2B runs use greedy decoding and a local boxed-answer scorer. Comparisons therefore concern methods within each model. Underlining marks the highest accuracy in each row at the displayed precision, including ties.}
\label{tab:cl-independent}
\begin{center}
\begin{tabular}{lrrrrr}
\toprule
Continual task & Vanilla & Mean-Grad & Replay & Ours & Replay+Ours \\
\midrule
\multicolumn{6}{l}{\textit{MiniCPM5-1B}} \\
FinQA
& 29.2 & 30.6 & 32.4 & 31.4 & \underline{34.4} \\
GPQA
& 35.4 & 38.0 & \underline{40.0} & 37.6 & 35.6 \\
SQuAD
& 24.4 & 22.2 & 28.0 & \underline{31.2} & 30.0 \\
HellaSwag
& 27.2 & 28.4 & 29.4 & 33.0 & \underline{33.4} \\
LIMA
& 23.4 & 22.2 & 23.0 & 31.0 & \underline{33.0} \\
UltraChat
& 26.2 & 23.2 & 21.6 & \underline{28.6} & 26.0 \\
Six-task average
& 27.6 & 27.4 & 29.1
& \underline{32.1} & \underline{32.1} \\
\midrule
\multicolumn{6}{l}{\textit{SmolLM3-3B}} \\
FinQA
& 45.4 & 45.4 & 47.6 & \underline{51.0} & 46.6 \\
GPQA
& 49.2 & 48.8 & 45.0 & \underline{49.6} & 46.2 \\
SQuAD
& 48.6 & 45.6 & 50.4 & 50.6 & \underline{50.8} \\
HellaSwag
& 48.6 & \underline{51.8} & 48.6 & 50.4 & 51.0 \\
LIMA
& 43.6 & 44.4 & 45.0 & 47.2 & \underline{51.4} \\
UltraChat
& 45.6 & 45.8 & 43.8 & \underline{48.0} & 44.6 \\
Six-task average
& 46.8 & 47.0 & 46.7
& \underline{49.5} & 48.4 \\
\midrule
\multicolumn{6}{l}{\textit{Qwen3.5-2B}} \\
FinQA
& 59.6 & \underline{60.4} & 54.8 & \underline{60.4} & 57.4 \\
GPQA
& 59.6 & 63.2 & 61.6 & 61.8 & \underline{64.4} \\
SQuAD
& 53.6 & \underline{60.0} & 38.0 & 57.6 & 47.2 \\
HellaSwag
& 50.2 & 57.4 & 43.8 & 55.6 & \underline{58.0} \\
LIMA
& 24.6 & 27.8 & 38.8 & 36.2 & \underline{56.2} \\
UltraChat
& 32.8 & 38.4 & 36.2 & 44.4 & \underline{52.8} \\
Six-task average
& 46.7 & 51.2 & 45.5
& 52.7 & \underline{56.0} \\
\bottomrule
\end{tabular}
\end{center}
\end{table}

\subsection{Extending Skill Protection to Coding}
\label{sec:coding-extension}
We evaluate coding skill prediction and retention on \emph{Generated Coding-10Skills}, a dataset of Python programming problems. On MiniCPM5-1B, GSD predicts which coding skills a program uses, and protecting the corresponding directions helps the model retain its ability to solve coding problems as it learns new tasks (Tables~\ref{tab:coding-recovery} and~\ref{tab:coding-retention-summary}).

\begin{table}[H]
\setlength{\tabcolsep}{4pt}
\caption{Coding retention on MiniCPM5-1B. Scores are execution pass@1 (\%) on the same held-out test set; base performance is $51.0\%$. The independent row averages six runs starting from the base checkpoint; sequential rows report performance after six tasks in the two orders. Underlining marks the best result in each row. Appendix~\ref{app:coding-retention} gives the task-level results.}
\label{tab:coding-retention-summary}
\begin{center}
\begin{tabular}{@{}lrrrrr@{}}
\toprule
Setting & Vanilla & Mean-Grad & Replay & Ours & Replay+Ours \\
\midrule
Independent average & 45.9 & 47.0 & 39.7 & \underline{48.1} & 43.1 \\
Sequential: forward & 44.2 & 41.4 & 41.4 & \underline{47.4} & 41.6 \\
Sequential: reverse & 29.4 & 35.4 & 35.6 & \underline{42.6} & 38.6 \\
\bottomrule
\end{tabular}
\end{center}
\end{table}

Protecting individual coding skills likewise concentrates gains on validation problems that use the selected skill (Appendix~\ref{app:coding-targeted-protection}). Performance remains broadly competitive with the other methods after independent adaptation and on all six tasks after each full sequence (Appendix~\ref{app:coding-continual-performance}, Table~\ref{tab:coding-continual}). The base continual task references (Appendix~\ref{app:continuation-base}, Table~\ref{tab:cl-base-reference}) provide pre-SFT context for the clear improvements in SQuAD F1 and LIMA response loss.

\suppressfloats[t]

% !TeX root = ../arxiv.tex

\section{Conclusion}

Human--machine skill alignment gives us a way to study learning in terms of the capabilities people recognize. Gradient Skill Decomposition identifies directions in parameter space that distinguish the skills used across solutions. Across three models, the method predicted combinations of skills from the gradients of held-out math solutions. The same procedure, applied with a coding vocabulary, also predicted the skills used in held-out programs. A gradient can thus reveal which skills are associated with a potential learning update, even when a solution draws on several skills at once.

Continual learning provides a behavioral test of this alignment. When we constrained updates along directions associated with a chosen skill, retention gains could concentrate on problems that required that skill. Protecting the full skill basis improved retention over standard LoRA while maintaining broadly comparable performance on new tasks. Once learned, the basis could be reused across successive tasks without replaying earlier examples. In our experiments, this required the same number of adaptation tokens as standard LoRA and added little training time.

These findings suggest a way to investigate how knowledge is organized and retained as models learn. Starting with a capability of interest, researchers can ask which directions in parameter space are associated with that capability and whether constraining changes along those directions helps the model retain it. The ability to name a skill, trace it in model updates, and test its preservation on new problems gives us an empirical basis for studying how capabilities persist through training.

\bibliography{\paperbibliography}
\bibliographystyle{\paperbibstyle}
\clearpage
% !TeX root = ../arxiv.tex
\appendix
\section*{Appendix}

% !TeX root = ../arxiv.tex
\section{Related Work}
\label{app:related-work}
\label{sec:related}

\paragraph{Gradient-based skill discovery.}
QDG clusters next-token gradients~\citep{NEURIPS2023_5b6346a0}; NPEFF factors per-example Fisher matrices and supports parameter interventions \citep{matena2026uncovering}. APD and SPD target mechanism discovery \citep{braun2025interpretabilityparameterspaceminimizing, bushnaq2025stochasticparameterdecomposition}. Our method learns a supervised gradient representation at a single checkpoint, recovering named skill combinations and deriving their protection directions for continued training.

\paragraph{Skill labeling and generation.}
Math Gen follows the LLM annotation and grouping approach of \citet{NEURIPS2024_2318d75a}. Instruct-SkillMix and STAT guide generation and training with skill descriptions~\citep{ICLR2025_473a9a75, ICLR2026_17d60fef}. Our method makes skill annotations actionable as protection targets in the model's update space.

\paragraph{Gradient and concept interpretability.}
TCAV probes specified concepts~\citep{pmlr-v80-kim18d}. GradSAE and Jacobian SAEs analyze influence and computations through derivatives \citep{shu-etal-2025-beyond, pmlr-v267-farnik25a}. SAE-SSV supports supervised steering in sparse activation spaces~\citep{he-etal-2025-sae}. Our method places named skills in parameter-gradient coordinates, where their directions constrain fine-tuning updates.

\paragraph{Continual learning.}
Replay rehearses prior examples \citep{NEURIPS2019_fa7cdfad, scialom-etal-2022-fine}. GEM and A-GEM constrain updates with task-wise and averaged memory gradients, respectively~\citep{NIPS2017_f8752278, chaudhry2018efficient}. OGD and GPM protect important subspaces \citep{pmlr-v108-farajtabar20a, saha2021gradient}. O-LoRA, InfLoRA, and GORP constrain adaptation through subspace structure \citep{wang-etal-2023-orthogonal, Liang_2024_CVPR, wang-etal-2025-continual}. However, they forcus on the sample level continual learning without examining the metacognitive knowledge the model can learn within its latent structure. Our method makes the protected subspace selectable by named skill, improving retention both on its own and with replay.

% !TeX root = ../arxiv.tex
\section{Implementation Details}
\label{sec:implementation-details}
We give the full estimator behind the two stages of Section~\ref{sec:method}. Algorithm~\ref{alg:skill-prediction} combines representation fitting, skill-direction extraction, and prediction for a new prompt--response pair.

  \begin{algorithm}[htb]
\caption{Learning skill directions and predicting skill labels}
\label{alg:skill-prediction}
\begin{algorithmic}[1]
\Require Base checkpoint $\boldsymbol{\theta}_0$; labeled prompt--response pairs
$\mathcal{D}_{\mathrm{tr}},\mathcal{D}_{\mathrm{val}}$; fixed LoRA-$A$ matrices;
layer ranks $\{\bar r^{(\ell)}\}_{\ell=1}^{m}$.
\Ensure Frozen factor maps $\{\boldsymbol{D}^{(\ell)}\}$, predictor
$h_{\boldsymbol{\psi}}$, thresholds $\{\tau_k\}$, and skill directions
$\{\widehat{\boldsymbol{S}}^{(\ell)}\}$ for Algorithm~\ref{alg:skill-projection}.
\State Freeze pretrained weights and LoRA-$A$; initialize every LoRA-$B$ to zero.
\For{each $(u_i,v_i,\boldsymbol{\phi}_i^{\mathrm{obs}})$ in
$\mathcal{D}_{\mathrm{tr}}\cup\mathcal{D}_{\mathrm{val}}$}
  \State Clear gradients and compute the mean response-token loss
  $\mathcal{L}_i(\boldsymbol{\theta}_0)$.
  \State Store $\boldsymbol{x}_i^{(\ell)}\gets
  \operatorname{vec}(\nabla_{\boldsymbol{B}^{(\ell)}}\mathcal{L}_i)$ for every layer;
  take no optimizer step.
\EndFor
\For{each layer $\ell$ independently}
  \State Estimate the centered covariance on a training subsample.
  \State $\boldsymbol{D}^{(\ell)}\gets\sqrt{p^{(\ell)}}
  [\widehat{\boldsymbol{v}}_1^{(\ell)},\ldots,
  \widehat{\boldsymbol{v}}_{\bar r^{(\ell)}}^{(\ell)}]$
  using its leading eigenvectors.
  \State $\widetilde{\boldsymbol{f}}_i^{(\ell)}\gets
  \boldsymbol{D}^{(\ell)\top}\boldsymbol{x}_i^{(\ell)}/p^{(\ell)}$
  for training and validation examples.
  \State Fit $\widehat{\boldsymbol{\Lambda}}^{(\ell)}$ by least squares
  on all training $(\widetilde{\boldsymbol{f}}_i^{(\ell)},
  \boldsymbol{x}_i^{(\ell)})$ pairs.
\EndFor
\State Concatenate layer factors to obtain $\widetilde{\boldsymbol{f}}_i$.
\State Fit a standardizer $T$ on training factors; define
$h_{\boldsymbol{\psi}}(\widetilde{\boldsymbol{f}})=
\operatorname{MLP}_{\boldsymbol{\psi}}(T(\widetilde{\boldsymbol{f}}))$.
\State Train with class-balanced binary cross-entropy; select the checkpoint
by validation loss.
\State Set the selected predictor to evaluation mode.
\State Select per-skill thresholds $\{\tau_k\}$ by validation sample Jaccard.
\For{each skill $k=1,\ldots,q$}
  \State $\widehat{\boldsymbol{c}}_k\gets
  \dfrac{1}{n_k^+}\sum_{i\in\mathcal{D}_{\mathrm{tr}}:
  \phi_{ik}^{\mathrm{obs}}=1}
  \nabla_{\widetilde{\boldsymbol{f}}_i}
  h_{\boldsymbol{\psi},k}(\widetilde{\boldsymbol{f}}_i)$,
  including the derivative of $T$.
  \State Partition $\widehat{\boldsymbol{c}}_k$ by layer and set
  $\widehat{\boldsymbol{s}}_k^{(\ell)}\gets
  \widehat{\boldsymbol{\Lambda}}^{(\ell)}
  \widehat{\boldsymbol{c}}_k^{(\ell)}$ for each $\ell$.
\EndFor
\State Freeze $\{\boldsymbol{D}^{(\ell)}\}$, $h_{\boldsymbol{\psi}}$,
$\{\tau_k\}$, and
$\widehat{\boldsymbol{S}}^{(\ell)}=
[\widehat{\boldsymbol{s}}_1^{(\ell)},\ldots,
\widehat{\boldsymbol{s}}_q^{(\ell)}]$.
\Statex \textbf{Prediction for a new prompt--response pair $(u,v)$:}
\State Extract $\{\boldsymbol{x}^{(\ell)}\}$ at the same fixed checkpoint
and LoRA initialization.
\State $\widetilde{\boldsymbol{f}}\gets
\operatorname{concat}_{\ell}
(\boldsymbol{D}^{(\ell)\top}\boldsymbol{x}^{(\ell)}/p^{(\ell)})$;
$\boldsymbol{\pi}\gets\sigma(h_{\boldsymbol{\psi}}
(\widetilde{\boldsymbol{f}}))$.
\State \Return $\widehat{\phi}_k=\mathbf{1}\{\pi_k\ge\tau_k\}$ for
$k=1,\ldots,q$.
\end{algorithmic}
\end{algorithm}

\subsection{From a Compositional Example to Skill Directions}
\begin{figure}[t]
\centering
  \includegraphics[width=\linewidth]{\paperroot 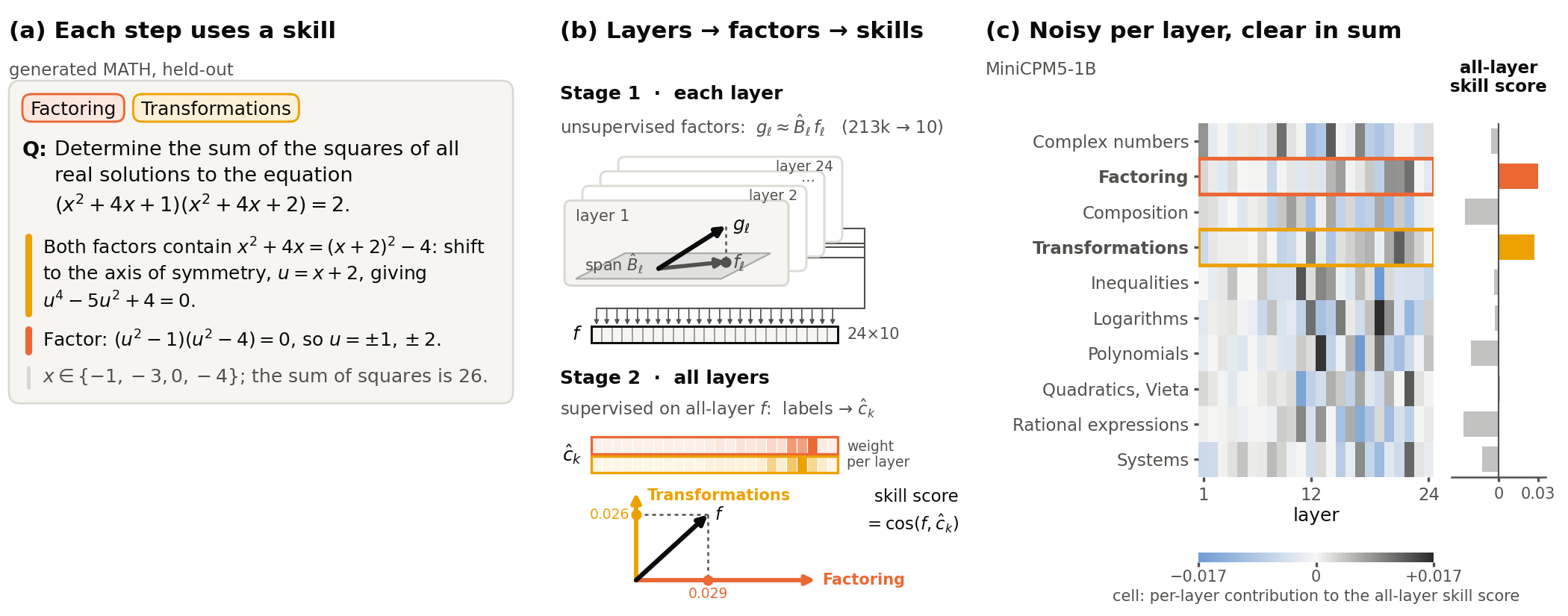}
\caption{A compositional Math Gen example. (a) A held-out problem and solution requiring Factoring Techniques and Function Transformations and Symmetry. (b) GSD converts the response gradient into layer-wise factors and then into skill scores. (c) MiniCPM5-1B assigns different contributions across layers, while their aggregate supports both annotated skills.}
\label{fig:skill-layer-example}
\end{figure}

Figure~\ref{fig:skill-layer-example} gives a concrete view of the full construction. The example solution combines Factoring Techniques with Function Transformations and Symmetry, so its response gradient contains evidence for both labels. GSD first represents that gradient with layer-wise factors, then the supervised recovery model associates the concatenated factors with the two annotated skills. Although the contribution of each layer varies, aggregating across depth yields positive scores for both skills. The example illustrates why the method estimates structure layer by layer but recovers a compositional skill set from the joint representation.

\subsection{Per-Example Gradient Extraction}
We extract gradients at the original checkpoint with all pretrained parameters and LoRA-$A$ matrices frozen, all LoRA-$B$ matrices initialized to zero, and only LoRA-$B$ requiring gradients. Each example is processed separately using the mean loss over unmasked response tokens; the prompt remains in the input as context. We directly flatten each layer's LoRA-$B$ gradient block using the fixed parameter order of $\boldsymbol{x}_i^{(\ell)}$. Extraction uses no optimizer step, gradient clipping, post hoc normalization, or averaging across examples. For each adapted weight matrix $W$, we compute $\nabla_B\mathcal L_i=(\nabla_W\mathcal L_i)A^\top$ directly by differentiating with respect to $B$, without forming the full weight gradient.

\subsection{Diversified Projection Construction (Stage 1)}
For each layer $\ell=1,\dots,m$, fix a training subsample $\mathcal{I}_\ell'\subset\{1,\dots,n_{\mathrm{train}}\}$ of size $n_\ell'$ (a seeded $10\%$ random draw from the training split) and form the centered sample covariance
\begin{align*}
  \bar{\boldsymbol{x}}_\ell' = \frac{1}{n_\ell'}\sum_{i\in\mathcal{I}_\ell'}\boldsymbol{x}_{i}^{(\ell)},
  \qquad
  \widehat{\boldsymbol{\Sigma}}_\ell'
  = \frac{1}{n_\ell'}\sum_{i\in\mathcal{I}_\ell'}
  \big(\boldsymbol{x}_{i}^{(\ell)}-\bar{\boldsymbol{x}}_\ell'\big)
  \big(\boldsymbol{x}_{i}^{(\ell)}-\bar{\boldsymbol{x}}_\ell'\big)^\top .
\end{align*}
Let $\widehat{\boldsymbol{v}}_1^{(\ell)},\dots,\widehat{\boldsymbol{v}}_{\bar r^{(\ell)}}^{(\ell)}$ be the leading $\bar r^{(\ell)}$ eigenvectors of $\widehat{\boldsymbol{\Sigma}}_\ell'$ and set
\begin{align*}
  \boldsymbol{D}^{(\ell)}
  = \sqrt{p^{(\ell)}}\,\big[\widehat{\boldsymbol{v}}_1^{(\ell)},\dots,\widehat{\boldsymbol{v}}_{\bar r^{(\ell)}}^{(\ell)}\big].
\end{align*}
The same $\boldsymbol{D}^{(\ell)}$ constructs factors on both the train and test splits, so the projection is fixed from training. It satisfies the boundedness, exogeneity, and significance conditions of \citet[Def.~3]{fan2024factoraugmentednetworks}, under which the working number of factors $\bar r^{(\ell)}\ge r^{(\ell)}$ may overestimate the true count without bias.

% !TeX root = ../arxiv.tex
\section{Protected Dataset and Skill-Recovery Protocol}
\label{sec:prediction-protocol}
\label{app:mathgen-construction}
This appendix describes the Generated-MATH protected dataset, its frozen splits, and the gradient-based skill-recovery protocol used in Section~\ref{sec:experimental-setup}. Generated-MATH provides explicit, compositional skill labels and an objective answer-accuracy metric. The protected training split is used to estimate the skill representation, and held-out examples are used for skill prediction and post-training protection evaluation as specified below.

\paragraph{Skill vocabulary and selection.}
Following the LLM-based skill-labeling and semantic-grouping approach of \citet{NEURIPS2024_2318d75a}, we first use Gemini 3.1 Pro to annotate problems in the original MATH dataset~\citep{hendrycksmath2021} with mathematical skill labels. We then use Gemini 3.1 Pro to group similar labels into clusters, forming a consolidated skill vocabulary. From the Algebra subject's vocabulary of 40 topics, Gemini 3.1 Pro selects ten skills with moderate scope and broad coverage, preserving their names from the vocabulary. Table~\ref{tab:mathgen-skills} lists the selected skills, which are fixed before generating the Math Gen questions.

\begin{table}[H]
\caption{Math Gen skill vocabulary and operational definitions.}
\label{tab:mathgen-skills}
\setlength{\tabcolsep}{4pt}
\begin{center}
\small
\begin{tabular}{@{}p{0.06\linewidth}p{0.35\linewidth}p{0.52\linewidth}@{}}
\toprule
ID & Skill & Operational meaning \\
\midrule
M01 & Complex Numbers & Manipulate complex numbers and use their algebraic properties to solve equations. \\
M02 & Factoring Techniques & Rewrite algebraic expressions as products to simplify expressions or solve equations. \\
M03 & Function Composition and Iteration & Compose functions or apply a function repeatedly to determine values or relations. \\
M04 & Function Transformations and Symmetry & Use shifts, reflections, scaling, or symmetry to relate functions and their graphs. \\
M05 & Inequality Solving and Constraints & Solve algebraic inequalities and determine values satisfying the stated constraints. \\
M06 & Logarithms & Apply logarithmic identities and exponential relationships to simplify expressions or solve equations. \\
M07 & Polynomial Operations & Expand, combine, divide, or evaluate polynomial expressions using their algebraic structure. \\
M08 & Quadratic Solving and Vieta's Formulas & Solve quadratic equations or relate their roots and coefficients using Vieta's formulas. \\
M09 & Rational Expressions and Equations & Simplify rational expressions or solve rational equations while respecting denominator restrictions. \\
M10 & Systems of Equations & Solve simultaneous equations by combining the constraints they impose on shared variables. \\
\bottomrule
\end{tabular}
\end{center}
\end{table}

\paragraph{Question generation.}
The exact selection and generation prompts appear in Section~\ref{app:experiment-prompts}. We form 30 generation groups: the ten individual skills, ten randomly selected pairs, and ten randomly selected triples. Pair and triple selection uses seed $20260506$. For each group, we request 1,000 questions from Qwen3.5-27B~\citep{qwen3.5}, giving 30,000 generation requests. Each prompt specifies the target skills and asks for a contest-style Algebra question at MATH level 3--5 difficulty, a worked solution, a single gradable final answer, and an explanation of how the target skills are used. For multi-skill groups, the prompt requires an integrated solution that uses all designated skills. The model also returns a difficulty annotation and five quality-check flags. Generation uses thinking mode with temperature $1.0$, top-$p$ $0.95$, top-$k$ $20$, and a maximum of 32,768 output tokens per request.

\paragraph{Validation, deduplication, and labels.}
Structured-output validation checks the requested subject and skill list, nonempty question, solution, and answer fields, and valid difficulty and quality-check fields. The retained outputs have all five model-reported quality flags set to true. This produces 22,386 accepted records. Deduplicating question text within each of the single-, two-, and three-skill categories leaves 7,773, 6,840, and 7,619 questions, respectively, for a total of 22,232. Each question's generation target list defines its ten-dimensional multi-hot label, with one, two, or three positive entries. The saved Qwen3.5-27B solution provides the reference completion used for gradient extraction and protected-task replay.

\paragraph{Frozen data splits.}
We stratify the data by skill-count category and target group. A seed-$0$ split reserves 20\% for testing; a seed-$1$ split assigns 12.5\% of the remaining training partition to validation. The final partitions contain 15,562 training, 2,224 validation, and 4,446 test examples, approximately 70/10/20\% of the dataset. We freeze these indices across models and methods. Skill-representation fitting and replay use the training partition; checkpoint and threshold selection use validation; skill prediction is reported on the full test split. Continual-learning evaluations use fixed subsets of that test split, as specified in Section~\ref{sec:continual-learning}.

\paragraph{Use in skill recovery and continual learning.}
All ten selected skills occur in at least $1{,}000$ examples
across the full dataset.
This dataset tests compositional skill recovery rather than only problem-level classification. Because a problem may require several algebra skills, its multi-hot annotation specifies which skills should be recovered from the response gradient. The same annotations define the protected skill space used during continual learning; they are not used to score the final answer.

Each problem is paired with its saved \texttt{Qwen/Qwen3.5-27B} solution. That response is the gradient target for every evaluated base model: it is not regenerated by MiniCPM5-1B, SmolLM3-3B, or Qwen3.5-2B and is not the original MATH reference solution. Gradients are computed only on assistant-response tokens. Skill protection in the independent runs is measured by boxed-answer accuracy on a fixed $500$-example subset of the frozen test split, sampled with seed $0$. Thus, skill prediction uses the problem's multi-hot labels, while protection uses answer correctness on unseen problems.

\subsection{Blinded Cross-Model Skill Audit}
\label{app:mathgen-skill-audit}
We assess whether requested skills are evidenced in the saved solutions using GPT-6.1 Terra, a different model from the Qwen3.5-27B generator. The audit covers $600$ distinct Math Gen test questions: $20$ per generation group, with $200$ each from the one-, two-, and three-skill categories. The annotator receives only the question, full reference solution, and fixed ten-skill vocabulary and definitions. Requested labels, requested cardinality, group identity, and student outcomes are hidden. The annotation prompt appears in Appendix~\ref{app:mathgen-audit-prompts}.

The prompt explicitly checks all ten skills, counting concrete core and supporting applications equally, including brief or routine uses that meet the skill definition. Each confirmed skill requires an exact solution excerpt; uncertain judgments do not count. For $N = 600$ questions, let $S_i$ and $P_i$ denote the requested and confirmed skill sets. We report question-level coverage, $N^{-1} \sum_i \mathbf{1}\{S_i \subseteq P_i\}$, and pooled requested-skill coverage, $\sum_i |S_i \cap P_i|/ \sum_i |S_i|$. Additional identified skills are ignored in both metrics; uncertain requested skills remain in the denominators.

Question-level coverage is $565/600$ ($94.17\%$), and pooled requested-skill coverage is $97.00\%$. The checklist confirms $1{,}164$ of $1{,}200$ requested memberships, with $5$ uncertain and $31$ not observed. The run uses high reasoning and an $8{,}192$-token output cap.

This post-hoc model audit reports requested-skill coverage, rather than annotation accuracy or precision. The judgments concern skill use in the supplied solutions, rather than necessity across all possible solutions or independent answer verification. The audit leaves the dataset labels and GSD experiments unchanged.

\subsection{Raw-Gradient Geometry}
\begin{figure}[t]
\centering
  \includegraphics[width=\linewidth]{\paperroot 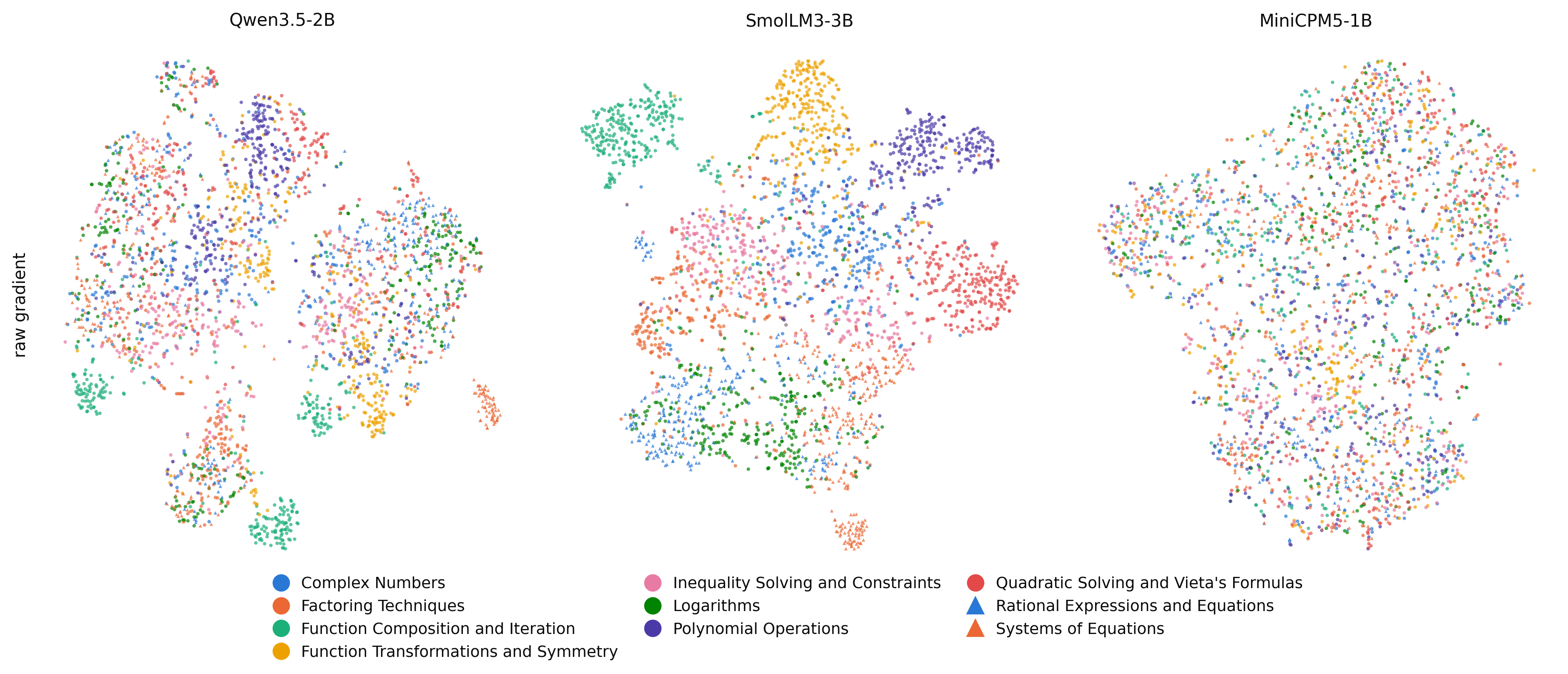}
\caption{Two-dimensional t-SNE visualizations of matched Math Gen examples in raw-gradient coordinates. Columns show Qwen3.5-2B, SmolLM3-3B, and MiniCPM5-1B; colors and markers denote annotated skills. The examples match those in the skill-aligned visualization in Figure~\ref{fig:skill-aligned-geometry}. Axes are local to each panel.}
\label{fig:raw-gradient-geometry}
\end{figure}

Figure~\ref{fig:raw-gradient-geometry} visualizes the same matched examples and models as Figure~\ref{fig:skill-aligned-geometry}, but before skill alignment. The annotated skills overlap substantially in raw-gradient space, with the strongest mixing for MiniCPM5-1B. Compared with the more coherent regions in the learned representation, these qualitative visualizations indicate that the skill organization is difficult to read directly from raw gradients and becomes more explicit after GSD alignment.

\subsection{Layer-wise Distribution of Skill Directions}
\label{app:layer-analysis}
\begin{figure}[t]
\centering
  \includegraphics[width=\linewidth]{\paperroot 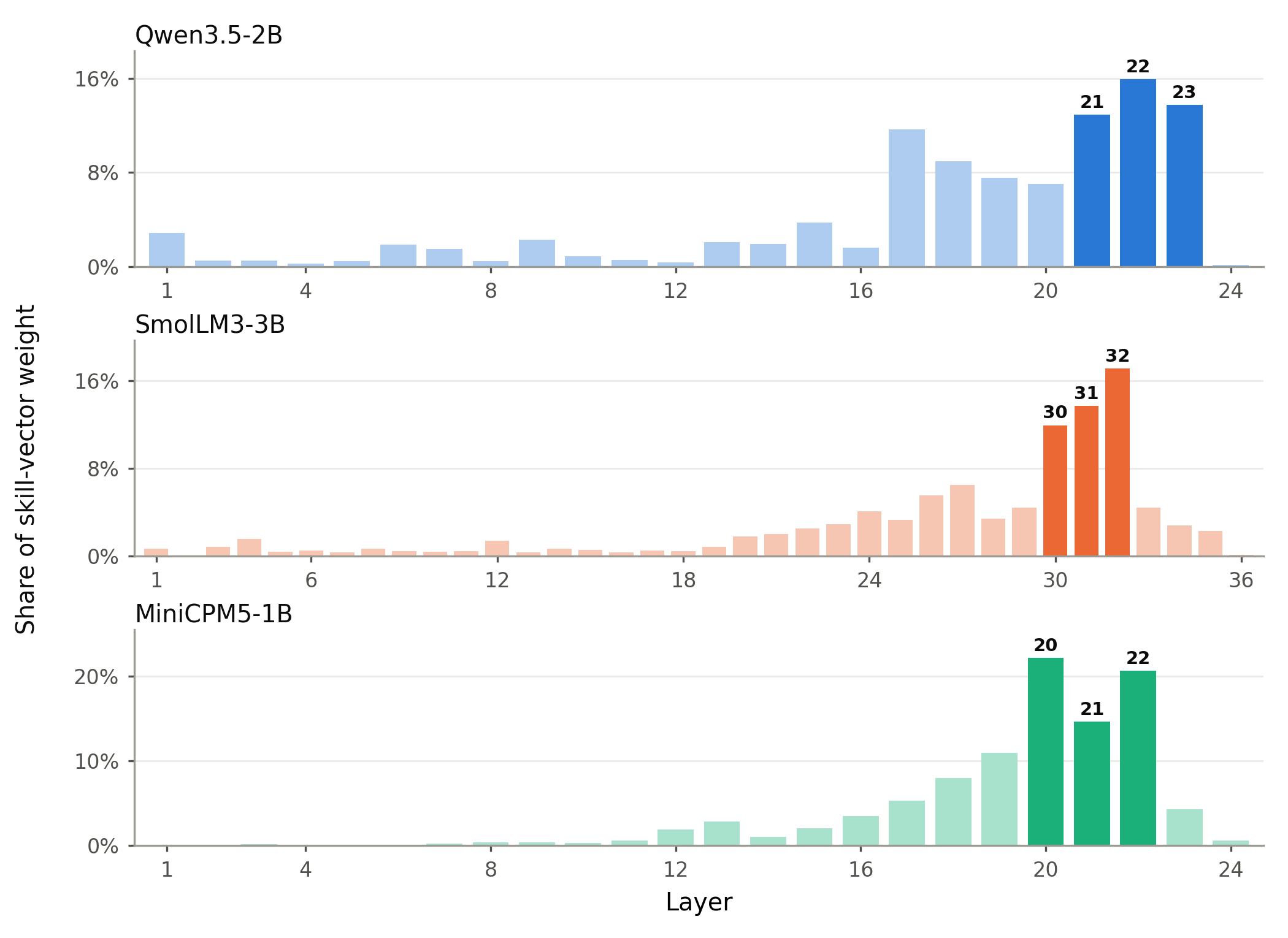}
\caption{Distribution of recovered skill-vector weight across transformer layers. Bars report each layer's normalized share for Qwen3.5-2B, SmolLM3-3B, and MiniCPM5-1B; darker bars identify the three largest shares within each model.}
\label{fig:layer-share-math}
\end{figure}

{
The recovered directions are distributed across depth but place their largest shares in upper layers (Figure~\ref{fig:layer-share-math}). The three largest shares occur at layers 21--23 for Qwen3.5-2B, 30--32 for SmolLM3-3B, and 20--22 for MiniCPM5-1B, while earlier layers retain nonzero weight. This pattern supports estimating factors layer-wise and aggregating across all layers rather than choosing a single block in advance.
\par}

% !TeX root = ../arxiv.tex
\section{Continual-SFT Datasets}
\label{sec:sft-datasets}
This section identifies the continual task datasets used in the experiments. Every source is converted to the experiment's common instruction--response representation. Classification and question-answering datasets use the registered answer as the response target, while instruction and dialogue datasets use the supplied assistant response.

\paragraph{Generated-MATH protection panel.}
The six continual task datasets are:
\begin{itemize}
  \item \textbf{FinQA} \citep{chen-etal-2021-finqa} contains questions requiring numerical reasoning over financial reports and tables. Continual task performance is answer F1.
  \item \textbf{GPQA} \citep{rein2024gpqa} contains expert-written graduate-level multiple-choice questions in biology, physics, and chemistry. Continual task performance is answer accuracy.
  \item \textbf{HellaSwag} \citep{zellers-etal-2019-hellaswag} is a multiple-choice commonsense sentence-completion task. Continual task performance is answer accuracy.
  \item \textbf{LIMA} \citep{NEURIPS2023_ac662d74} contains curated instruction--response demonstrations. Continual task performance is held-out assistant-response loss.
  \item \textbf{SQuAD} \citep{rajpurkar-etal-2016-squad} is an extractive reading-comprehension dataset. Continual task performance is answer F1.
  \item \textbf{UltraChat} \citep{ding-etal-2023-enhancing} contains multi-turn instructional conversations. Continual task performance is held-out assistant-response loss.
\end{itemize}

For each continual task, seed $0$ shuffles one held-out evaluation pool, reserves its first half for validation and learning-rate selection, and uses the disjoint second half for final testing. The final test sizes are $250$ for FinQA, HellaSwag, SQuAD, and UltraChat; $45$ for GPQA; and $103$ for LIMA. Within each task, all evaluated methods use the same final-test records. The $500$-example cap does not truncate any of these test halves. MiniCPM5-1B uses a $512$-token generation cap for FinQA and SQuAD; SmolLM3-3B and Qwen3.5-2B use a $64$-token cap.
Table~\ref{tab:test-record-audit} gives the evaluated-record hashes used to verify that the methods compare on the same final-test examples.

\begin{table}[htbp]
\caption{Continual task record fingerprints. SHA-256 hash chunks in each cell are concatenated from top to bottom.}
\label{tab:test-record-audit}
\setlength{\tabcolsep}{4pt}
\begin{center}
\begin{tabular}{@{}lrrll@{}}
\toprule
Continual task & Pool & Records & Metric & SHA-256 \\
\midrule
FinQA & 500 & 250 & F1 & \shortstack[l]{\texttt{22280da0b85d6ed9}\\\texttt{4d5caaba33f8cec1}\\\texttt{ae7b85e4207fb98b}\\\texttt{ef76e69b4a3b9536}} \\
GPQA & 89 & 45 & Accuracy & \shortstack[l]{\texttt{23a330d81ce05379}\\\texttt{b82e6b5d7120d24b}\\\texttt{6fe2e6eb8127f0ae}\\\texttt{ea90ae641eed37e9}} \\
HellaSwag & 500 & 250 & Accuracy & \shortstack[l]{\texttt{f037b40c60da3acb}\\\texttt{6bc32982bcc45f5d}\\\texttt{7bf6b1b416a45227}\\\texttt{8c09c61b5a7a11b4}} \\
LIMA & 206 & 103 & Loss & \shortstack[l]{\texttt{825fabe41d076723}\\\texttt{0f71349286acf4de}\\\texttt{5ea51b41370c06df}\\\texttt{846988db5178c6cf}} \\
SQuAD & 500 & 250 & F1 & \shortstack[l]{\texttt{bf8987fb121065fc}\\\texttt{fe7e9604248a68c0}\\\texttt{4336d15d1d2e4342}\\\texttt{cdaeda782acd62d2}} \\
UltraChat & 500 & 250 & Loss & \shortstack[l]{\texttt{3ab5765107804b80}\\\texttt{833a28e0f50f0dde}\\\texttt{0cf4269f92eefdbb}\\\texttt{0f9274a57ea0de3e}} \\
\bottomrule
\end{tabular}
\end{center}
\end{table}

\paragraph{Replay construction and evaluation alignment.}
Vanilla, Mean-Grad, and Ours train only on continual task examples. Replay and Replay+Ours use the same $20\%$ protected-token replay mixture; protected validation and test rows are never replayed. The replay target construction is identical for Replay and Replay+Ours. Ours and Replay+Ours are the two variants of our skill-projection method.

Protected-task and continual task results for each model--dataset setting come from the same final checkpoint. All methods within a setting use the same selected learning rate. Protected methods use the same protected final-test split, and continual task methods use test partitions with identical fingerprints. Reported independent results come from final-test artifacts; Test-200 monitoring and sequential-stage validation values are not substituted. Accuracy and F1 are expressed as percentages, while loss remains on its native scale. LIMA and UltraChat loss is mean response-token negative log-likelihood, so comparisons of its raw value are most meaningful within a model.

% !TeX root = ../arxiv.tex
\section{Continual Fine-Tuning Protocol}
\label{sec:cl-protocol}
This appendix specifies the continual-learning pipeline of Section~\ref{subsec:sft}: how the frozen skill basis is built, how the projection is applied during SFT, and how retention and acquisition are measured. Algorithm~\ref{alg:skill-projection} uses the skill directions returned by Algorithm~\ref{alg:skill-prediction}. Setting the replay ratio to zero or $0.20$ yields Ours or Replay+Ours, respectively. 

  \begin{algorithm}[htb]
\caption{Continual learning with skill projection and optional replay}
\label{alg:skill-projection}
\begin{algorithmic}[1]
\Require Base checkpoint $\boldsymbol{\theta}_0$; skill directions
$\{\widehat{\boldsymbol{S}}^{(\ell)}\}$ from
Algorithm~\ref{alg:skill-prediction}; protected skills $\mathcal{K}$;
continual tasks $\mathcal{D}_1,\ldots,\mathcal{D}_T$; the same LoRA-$A$
matrices; optional protected training buffer $\mathcal{R}$ and replay token ratio $\beta$.
\Ensure Adapted LoRA-$B$ parameters satisfying the selected subspace constraints.
\State Freeze pretrained weights and LoRA-$A$; initialize LoRA-$B$ to zero.
\For{each layer $\ell$}
  \State $\boldsymbol{Q}^{(\ell)}\gets
  \operatorname{orth}(\widehat{\boldsymbol{S}}^{(\ell)}_{:,\mathcal{K}})$
  using a thin SVD and retaining its numerical rank.
\EndFor
\State Freeze $\{\boldsymbol{Q}^{(\ell)}\}$ for all continual training stages.
\For{each task $t=1,\ldots,T$}
  \State Save $\boldsymbol{b}_{\mathrm{start}}^{(\ell)}\gets
  \operatorname{vec}(\boldsymbol{B}^{(\ell)})$ for every layer.
  \For{each optimizer step on $\mathcal{D}_t$}
    \State Draw continual task micro-batches and, if $\beta>0$, replay from
    $\mathcal{R}$ under the protected-to-new completion-token budget $\beta$.
    \State Accumulate gradients of the mean completion-token loss over
    continual task and replay tokens.
    \State Apply the optimizer step to LoRA-$B$, producing
    $\{\boldsymbol{B}_{\mathrm{cand}}^{(\ell)}\}$.
    \For{each layer $\ell$}
      \State $\boldsymbol{\Delta}^{(\ell)}\gets
      \operatorname{vec}(\boldsymbol{B}_{\mathrm{cand}}^{(\ell)})-
      \boldsymbol{b}_{\mathrm{start}}^{(\ell)}$.
      \State $\boldsymbol{b}^{(\ell)}\gets
      \boldsymbol{b}_{\mathrm{start}}^{(\ell)}+
      \boldsymbol{\Delta}^{(\ell)}-
      \boldsymbol{Q}^{(\ell)}(
      \boldsymbol{Q}^{(\ell)\top}\boldsymbol{\Delta}^{(\ell)})$.
      \State Reshape $\boldsymbol{b}^{(\ell)}$ into
      $\boldsymbol{B}^{(\ell)}$ in the same fixed parameter order.
    \EndFor
  \EndFor
\EndFor
\State \Return the adapted model.
\end{algorithmic}
\smallskip
\textit{Variants.} Ours uses $\beta=0$; Replay+Ours uses $\beta=0.20$ with token-proportional loss. Independent runs invoke the algorithm separately for each task from the original checkpoint. Sequential runs carry the adapter across tasks while retaining the same frozen bases.
\end{algorithm}

\subsection{Frozen Skill Basis (Stage 2)}
The projection basis is built once from the cached Stage-1 loadings and Stage-2 skill directions, then frozen. Because the factors and loadings are estimated per layer (Appendix~\ref{sec:implementation-details}), we map each factor-space skill direction into the matching LoRA-$B$ coordinates. For layer $\ell$ we form
\begin{align*}
  \widehat{\boldsymbol{S}}^{(\ell)}
  = \widehat{\boldsymbol{\Lambda}}^{(\ell)}\widehat{\boldsymbol{C}}^{(\ell)}
  \in \mathbb{R}^{p^{(\ell)}\times q},
\end{align*}
where $\widehat{\boldsymbol{C}}^{(\ell)}$ contains the rows of $\widehat{\boldsymbol{C}}$ associated with layer $\ell$. For a selected skill set $\mathcal{K}$, retain the corresponding columns of $\widehat{\boldsymbol{S}}^{(\ell)}$. A thin singular value decomposition, retaining its numerical rank $\rho_\ell$, gives $\boldsymbol{Q}^{(\ell)} \in \mathbb{R}^{p^{(\ell)} \times \rho_\ell}$ with orthonormal columns spanning the protected subspace at that layer. The main retention experiments protect all $q$ skills; selected subsets use the same construction with restricted $\mathcal{K}$. The bases are frozen throughout continual task training.

\subsection{Skill Projection during LoRA-SFT}
We freeze LoRA-$A$ and the pretrained parameters and train LoRA-$B$. At the beginning of each continual training stage, we save the flattened adapter parameters $\boldsymbol{b}_{\mathrm{start}}^{(\ell)}$. After gradient accumulation and each optimizer step, let $\boldsymbol{\Delta}^{(\ell)} = \boldsymbol{b}_{\mathrm{cand}}^{(\ell)} - \boldsymbol{b}_{\mathrm{start}}^{(\ell)}$ be the cumulative change from that fixed stage anchor. We assign
\begin{align*}
  \boldsymbol{b}^{(\ell)} \leftarrow
  \boldsymbol{b}_{\mathrm{start}}^{(\ell)}
  +\boldsymbol{\Delta}^{(\ell)}
  -\boldsymbol{Q}^{(\ell)}\big(\boldsymbol{Q}^{(\ell)\top}
    \boldsymbol{\Delta}^{(\ell)}\big).
\end{align*}
The projection strength is one. Projection occurs once per optimizer step, after accumulation over four micro-batches. Each layer costs $O(p^{(\ell)}\rho_\ell)$ for the projection. Replay+Ours applies the same operation after optimizing the combined continual task and replay loss. Independent runs start from the original checkpoint; sequential runs carry the adapter across tasks and reset the projection anchor at each stage.

\paragraph{Training and evaluation protocol.}
The independent experiments evaluate MiniCPM5-1B, SmolLM3-3B, and Qwen3.5-2B with seed $0$. For each model--dataset setting, Vanilla continual task validation selects a learning rate from $\{10^{-5},5\!\times\!10^{-5},10^{-4}\}$; that selected rate is shared by all five methods. Each continual task starts independently from the raw checkpoint. The separate bidirectional sequential experiment uses MiniCPM5-1B, half-sized task-training samples, and a fixed learning rate of $5\times10^{-5}$. Its intermediate stage scores use Validation-200 and its final scores use Test-200, so they are not combined with the independent Test-500 scores.

\paragraph{Protected-task decoding.}
Math Gen evaluation uses each model's native chat template with thinking disabled. MiniCPM5-1B uses temperature $0.7$, top-$p$ $0.95$, and an 8,192-token output cap; SmolLM3-3B uses $0.6$, $0.95$, and the same cap. These models use Math-Verify to check boxed-answer equivalence. The reported Qwen3.5-2B runs use greedy decoding with a 16,384-token cap and the earlier local boxed-answer scorer.

% !TeX root = ../arxiv.tex
\section{Continual Task Performance}
\label{app:continuation-performance}
\label{app:continuation-base}

We test whether protecting math skills affects how well three models learn six continual tasks, fine-tuning each model on one task at a time from its original checkpoint. GSD improves math retention while achieving broadly comparable performance to other methods on the continual tasks.

\paragraph{Base performance on continual tasks.}
Table~\ref{tab:cl-base-reference} reports continual task performance before SFT, providing the base references for interpreting the learning outcomes after adaptation.

\begin{table}[H]
\setlength{\tabcolsep}{6pt}
\caption{Base-model continual task performance before SFT. F1 and accuracy are percentages; response-token loss is on its native scale. These references contextualize the post-SFT results in Table~\ref{tab:cl-new-task}; comparisons are indicative rather than exact matched gains.}
\label{tab:cl-base-reference}
\begin{center}
\begin{tabular}{@{}llrrr@{}}
\toprule
Task & Metric & MiniCPM5-1B & SmolLM3-3B & Qwen3.5-2B \\
\midrule
FinQA & F1 $\uparrow$ & 0.07 & 0.05 & 0.03 \\
GPQA & Accuracy $\uparrow$ & 22.2 & 28.9 & 26.7 \\
SQuAD & F1 $\uparrow$ & 9.97 & 11.82 & 12.68 \\
HellaSwag & Accuracy $\uparrow$ & 48.5 & 69.5 & 58.0 \\
LIMA & Loss $\downarrow$ & 2.509 & 2.077 & 2.137 \\
UltraChat & Loss $\downarrow$ & 1.283 & 1.056 & 1.221 \\
\bottomrule
\end{tabular}
\end{center}
\end{table}

\paragraph{Continual task performance after SFT.}
Table~\ref{tab:cl-new-task} reports performance on each continual task dataset after independent fine-tuning. These scores come from the same final checkpoints as the Math Gen retention results in Table~\ref{tab:cl-independent}. Each model--task setting uses the learning rate selected by Vanilla's continual task validation score, shared across all five methods. The held-out test partitions and metrics are described in Section~\ref{sec:sft-datasets}. Compared with the base references in Table~\ref{tab:cl-base-reference}, the post-SFT results in Table~\ref{tab:cl-new-task} show substantial reading-comprehension gains and lower dialogue loss across the compared methods. GSD retains these learning benefits: continual task performance is comparable to the other SFT methods, with modest improvements in some settings, while Math Gen retention is stronger (Table~\ref{tab:cl-independent}). This joint comparison shows that GSD protects existing skills while preserving effective continual task learning.

\begin{table}[H]
\setlength{\tabcolsep}{4pt}
\caption{Continual task test performance after independent fine-tuning. F1 and accuracy are percentages (higher is better); loss is mean assistant-response-token negative log-likelihood (lower is better). Ours and Replay+Ours are our skill-projection variants without and with replay. Metrics are reported separately because their scales differ. FinQA and SQuAD use generation caps of 512 tokens for MiniCPM5-1B and 64 tokens for SmolLM3-3B and Qwen3.5-2B; method comparisons use the same evaluation settings within each model.}
\label{tab:cl-new-task}
\begin{center}
\begin{tabular}{@{}llrrrrr@{}}
\toprule
Task & Metric & Vanilla & Mean-Grad & Replay & Ours & Replay+Ours \\
\midrule
\multicolumn{7}{l}{\textit{MiniCPM5-1B}} \\
FinQA & F1 $\uparrow$ & 3.6 & 3.2 & 2.8 & 3.2 & 2.4 \\
GPQA & Accuracy $\uparrow$ & 22.2 & 22.2 & 20.0 & 20.0 & 22.2 \\
SQuAD & F1 $\uparrow$ & 78.3 & 78.7 & 78.0 & 77.3 & 77.4 \\
HellaSwag & Accuracy $\uparrow$ & 48.4 & 48.4 & 48.4 & 48.4 & 48.0 \\
LIMA & Loss $\downarrow$ & 2.427 & 2.428 & 2.428 & 2.429 & 2.431 \\
UltraChat & Loss $\downarrow$ & 1.203 & 1.203 & 1.204 & 1.204 & 1.205 \\
\midrule
\multicolumn{7}{l}{\textit{SmolLM3-3B}} \\
FinQA & F1 $\uparrow$ & 2.6 & 2.6 & 2.2 & 2.8 & 4.2 \\
GPQA & Accuracy $\uparrow$ & 24.4 & 20.0 & 20.0 & 24.4 & 26.7 \\
SQuAD & F1 $\uparrow$ & 84.6 & 85.0 & 84.9 & 85.5 & 84.9 \\
HellaSwag & Accuracy $\uparrow$ & 74.4 & 74.0 & 74.0 & 73.6 & 74.0 \\
LIMA & Loss $\downarrow$ & 1.941 & 1.941 & 1.941 & 1.941 & 1.943 \\
UltraChat & Loss $\downarrow$ & 0.947 & 0.947 & 0.947 & 0.947 & 0.948 \\
\midrule
\multicolumn{7}{l}{\textit{Qwen3.5-2B}} \\
FinQA & F1 $\uparrow$ & 2.8 & 2.8 & 2.0 & 2.8 & 2.0 \\
GPQA & Accuracy $\uparrow$ & 28.9 & 28.9 & 28.9 & 31.1 & 28.9 \\
SQuAD & F1 $\uparrow$ & 88.3 & 88.9 & 88.0 & 88.5 & 87.4 \\
HellaSwag & Accuracy $\uparrow$ & 62.4 & 62.4 & 62.8 & 62.4 & 62.4 \\
LIMA & Loss $\downarrow$ & 2.038 & 2.037 & 2.036 & 2.039 & 2.037 \\
UltraChat & Loss $\downarrow$ & 1.004 & 1.004 & 1.004 & 1.004 & 1.004 \\
\bottomrule
\end{tabular}
\end{center}
\end{table}

\FloatBarrier

% !TeX root = ../arxiv.tex
\section{Sequential Continual Learning}
\label{app:sequential-cl}
We track math retention and continual-task performance as MiniCPM5-1B learns six tasks in forward and reverse order, reusing one skill basis throughout. In both orders, GSD achieves higher final math accuracy than the competitors, while they perform similarly on continual tasks when evaluated immediately after each training stage.

\begin{figure*}[tbp]
\centering
  \includegraphics[width=0.82\textwidth]{\paperroot 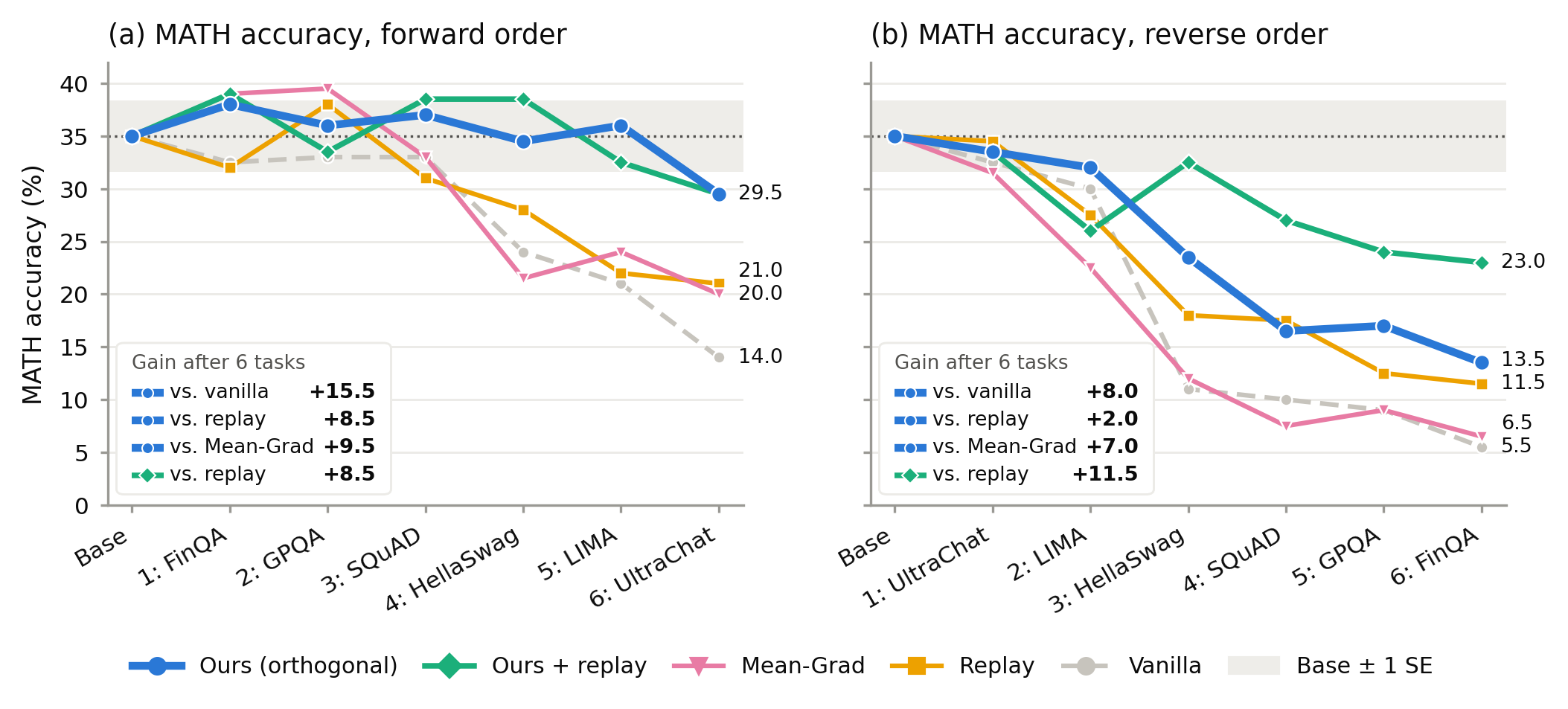}
  \includegraphics[width=0.76\textwidth]{\paperroot 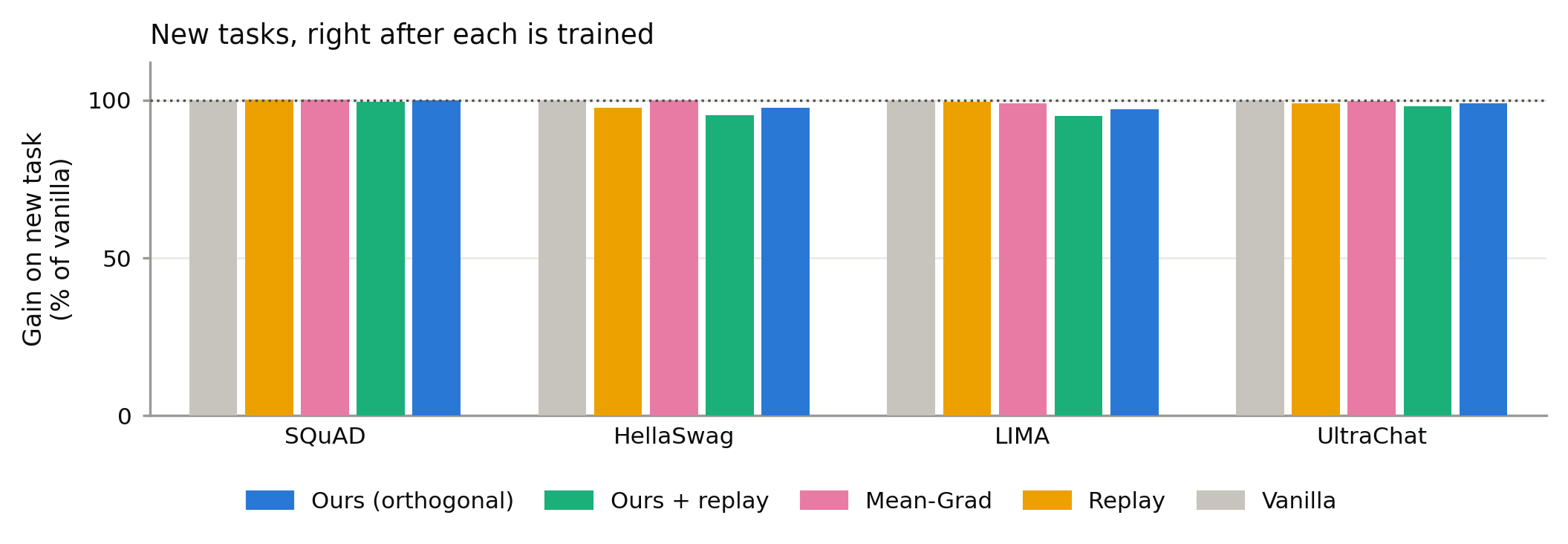}
\caption{Protected Math Gen retention and continual task acquisition during sequential continual learning on MiniCPM5-1B. Panels (a) and (b) show boxed-answer accuracy (\%) on the fixed Math Gen Validation-200 panel after each stage of the forward and reverse task orders. ``Base'' is the original checkpoint; the dotted line and shaded band show its accuracy and $\pm1$ standard error. The forward order is FinQA, GPQA, SQuAD, HellaSwag, LIMA, and UltraChat; the reverse order inverts it. The lower panel shows each displayed continual task metric immediately after its training stage as a percentage of the corresponding Vanilla score, normalized to $100\%$. Table~\ref{tab:cl-sequential} reports final protected accuracy on the separate Test-200 panel.}
\label{fig:cl-sequential}
\end{figure*}

We use a fixed learning rate of $5\times10^{-5}$. Figure~\ref{fig:cl-sequential} tracks Math Gen accuracy, and Table~\ref{tab:cl-sequential} reports final Test-200 results. Ours raises final accuracy from $14.5\%$ to $27.0\%$ in the forward order and from $4.0\%$ to $22.0\%$ in reverse. Replay+Ours reaches $32.0\%$ and $28.0\%$, exceeding Replay by $9.0$ and $14.0$ percentage points and achieving the best final retention in both orders.

\textbf{Continual task performance during the sequential training.}
The lower panel of Figure~\ref{fig:cl-sequential} shows that the displayed continual task metrics remain close to Vanilla immediately after each task is trained. This extends the independent continual task finding in Appendix~\ref{app:continuation-performance}: SFT improves reading comprehension and dialogue modeling over the base references in Table~\ref{tab:cl-base-reference}, and GSD maintains competitive continual task performance as adaptation continues. The combined result is stronger protection of existing skills with continued ability to adapt. The sequential scores assess immediate acquisition at each stage, rather than retention of earlier continual tasks after later training. 

\begin{table}[!htb]
\setlength{\tabcolsep}{6pt}
\caption{Final Math Gen accuracy (\%) for MiniCPM5-1B after six sequential tasks; higher is better. Task orders follow Figure~\ref{fig:cl-sequential}. Evaluation uses Test-200, separate from the validation trajectories and independent test evaluation; base accuracy is $32.5\%$. Mean-Grad is mean-gradient projection. Ours and Replay+Ours use skill projection without and with replay, respectively. Underlining marks each row's best result.}
\label{tab:cl-sequential}
\begin{center}
\begin{tabular}{lrrrrr}
\toprule
Order & Vanilla & Mean-Grad & Replay & Ours & Replay+Ours \\
\midrule
Forward & 14.5 & 16.0 & 23.0 & 27.0 & \underline{32.0} \\
Reverse & 4.0 & 9.0 & 14.0 & 22.0 & \underline{28.0} \\
\bottomrule
\end{tabular}
\end{center}
\end{table}
% !TeX root = ../arxiv.tex
\section{Coding Skills: Dataset and Experiments}
\label{app:coding-experiments}
We use MiniCPM5-1B to test whether gradients reveal the skills used in reference programs and whether protecting those skills preserves coding performance during fine-tuning. GSD predicts coding skills with $92.3\%$ mean Jaccard overlap and improves coding retention over Vanilla in both six-task orders (Section~\ref{sec:coding-extension}). The selected-skill experiment appears alongside its math counterpart in Appendix~\ref{app:coding-targeted-protection}.

\subsection{Dataset Construction and Skill Vocabulary}
\label{app:coding-data}
We use the \emph{semantic-v2} version of \emph{Generated Coding-10Skills} to evaluate both skill-label recovery and program correctness on held-out problems.

The skill taxonomy is derived from $974$ MBPP problems and their reference implementations. Code-grounded annotations are consolidated into $56$ broad families, from which ten reusable skills are selected for their support and opportunities for composition (Table~\ref{tab:coding-skills}). Thirty generation groups comprise the ten individual skills, ten selected pairs, and ten selected triples.

Qwen3.8-27B generates Python function problems from prompts containing skill definitions and no worked examples. Each generated record includes an explicit specification, a reference program, three public tests, at least ten private tests, and evidence for the requested skills. The prescribed skill groups supply the target skill sets. Skill IDs, private tests, and reference programs are withheld from the student during program-generation evaluation.

Acceptance requires a valid schema, successful execution of the reference program on its supplied tests, source-overlap checks, and normalized prompt/program duplicate checks. This yields $30{,}000$ accepted problems, $1{,}000$ per group. Contract-aware semantic deduplication and a sampled independent quality review produce the final $27{,}337$ problems. The corpus contains $8{,}923$ single-skill, $8{,}911$ two-skill, and $9{,}503$ three-skill problems. Correctness is supported by executable tests and sampled review; this is not exhaustive independent verification of every generated problem.

Splits are assigned by question, template, and semantic family so that related problems do not cross splits, with approximate stratification by skill, target combination, and skill cardinality. Training, validation, and test contain $19{,}137$, $2{,}734$, and $5{,}466$ problems, respectively. All $30$ target combinations occur in every split: the held-out evaluation concerns new problems and template families within known compositions. Protected coding accuracy is evaluated on a fixed $500$-problem panel from the test split.

\begin{table}[!htbp]
\caption{Coding skill vocabulary and operational definitions in Generated Coding-10Skills.}
\label{tab:coding-skills}
\setlength{\tabcolsep}{4pt}
\begin{center}
\small
\begin{tabular}{@{}p{0.06\linewidth}p{0.35\linewidth}p{0.52\linewidth}@{}}
\toprule
ID & Skill & Operational meaning \\
\midrule
C01 & Predicate filtering & Keep or exclude elements according to an explicit Boolean condition. \\
C02 & Scalar aggregation and summary statistics & Reduce a collection to totals, means, products, or other scalar summaries. \\
C03 & Frequency counting and multiset operations & Build or compare occurrence counts, frequency maps, or multisets. \\
C04 & Set operations and deduplication & Apply membership, uniqueness, intersection/difference, or ordered deduplication. \\
C05 & Comparison sorting and order-based canonicalization & Sort by a comparison rule or produce a canonical ordering. \\
C06 & Extremum and ranked selection & Select minima, maxima, ranked elements, or top-k values with explicit tie rules. \\
C07 & Regular expressions & Use regex matching, extraction, validation, or substitution. \\
C08 & Literal matching, segmentation, and replacement & Find, split, segment, or replace literal strings without regex as the central operation. \\
C09 & Local and aligned sequence scanning & Inspect neighboring elements, windows, aligned pairs, or local runs. \\
C10 & Positional sequence access and reconstruction & Index, slice, rearrange, or reconstruct sequences using positions. \\
\bottomrule
\end{tabular}
\end{center}
\end{table}
\FloatBarrier

\subsection{Skill Recovery and Adaptation Protocol}
\label{app:coding-protocol}
We train a predictor on reference-program gradients and use its skill directions for protection during adaptation (Section~\ref{sec:method}). On held-out coding problems, the predictor recovers the entire annotated skill set in $83.3\%$ of cases. The representation and multilabel predictor are fitted on the coding training split, and per-skill thresholds are selected by validation Jaccard. Table~\ref{tab:coding-recovery} reports recovery on the held-out test split. Oracle Jaccard uses the true skill count and is a diagnostic.

Protected performance is coding accuracy on the fixed held-out panel, with one sampled program per problem. A program is correct if it passes all evaluation tests. The base model's accuracy is $51.0\%$. All methods freeze the pretrained weights and LoRA-A and train LoRA-B. Independent runs start from the base checkpoint and train for one epoch; all coding experiments use seed $0$. Within each continual task, methods share the learning rate selected by Vanilla on validation data.

Baselines and adaptation follow Section~\ref{sec:continual-learning}, using coding examples for protected gradients and replay. The coding basis remains fixed during adaptation. Replay and Replay+Ours use a protected-to-continual-task completion-token ratio of $0.20$.

\begin{table}[!htbp]
\caption{Coding skill recovery (\%) for
MiniCPM5-1B on the held-out test split. Non-oracle predictions
use validation-selected thresholds.}
\label{tab:coding-recovery}
\begin{center}
\begin{tabular}{rrrrrr}
\toprule
Precision & Recall & F1 & Jaccard & Exact match & Oracle Jaccard \\
\midrule
94.73 & 95.94 & 94.57 & 92.32 & 83.33 & 96.89 \\
\bottomrule
\end{tabular}
\end{center}
\end{table}

\subsection{Coding Retention during Independent and Sequential Adaptation}
\label{app:coding-retention}
We measure coding accuracy after learning each new task independently and after learning all six in sequence. GSD improves coding accuracy over Vanilla by $2.2$ percentage points on average after independent fine-tuning and retains the highest coding accuracy of the five methods after both six-task sequences (Tables~\ref{tab:coding-independent} and~\ref{tab:coding-sequential}). Ours exceeds Vanilla on five tasks and ties on GPQA, with the highest six-task average. Mean-Grad remains competitive on individual tasks, but Ours improves its average by $1.1$ percentage points. Replay is less effective in this setting; Replay+Ours improves on Replay but does not exceed projection alone on average.

\begin{table}[!htbp]
\caption{Coding accuracy (\%) after independent continual task fine-tuning of MiniCPM5-1B. Each run starts from the base checkpoint. Underlining marks the best score in each row; the average is across the six independent runs.}
\label{tab:coding-independent}
\setlength{\tabcolsep}{4pt}
\begin{center}
\begin{tabular}{@{}lrrrrr@{}}
\toprule
Continual task & Vanilla & Mean-Grad & Replay & Ours & Replay+Ours \\
\midrule
FinQA & 44.6 & \underline{45.8} & 34.8 & 45.6 & 41.4 \\
GPQA & 49.8 & 49.8 & 50.0 & 49.8 & \underline{51.2} \\
SQuAD & 45.2 & 44.6 & 40.2 & \underline{50.0} & 44.4 \\
HellaSwag & 41.8 & \underline{49.2} & 37.6 & 47.6 & 41.8 \\
LIMA & 45.2 & 44.2 & 35.0 & \underline{45.8} & 38.6 \\
UltraChat & 48.8 & 48.4 & 40.6 & \underline{49.8} & 41.4 \\
Six-task average & 45.90 & 47.00 & 39.70 & \underline{48.10} & 43.13 \\
\bottomrule
\end{tabular}
\end{center}
\end{table}

\paragraph{Sequential coding retention.}
A single adapter is trained through the six continual tasks with a fixed coding basis. The forward order is FinQA, GPQA, SQuAD, HellaSwag, LIMA, and UltraChat; the reverse order inverts it. Table~\ref{tab:coding-sequential} reports final protected coding performance. Ours achieves the highest retention in both orders, improving over Vanilla by $3.2$ and $13.2$ percentage points.

\begin{table}[H]
\caption{Protected coding performance on MiniCPM5-1B after six sequential continual tasks. Scores are coding accuracy (\%) on the fixed held-out panel; base performance is $51.0\%$. The reverse order inverts the forward order. Underlining marks the best result in each row. Continual task scores are reported separately in Table~\ref{tab:coding-continual}.}
\label{tab:coding-sequential}
\setlength{\tabcolsep}{4pt}
\begin{center}
\begin{tabular}{@{}lrrrrr@{}}
\toprule
Order & Vanilla & Mean-Grad & Replay & Ours & Replay+Ours \\
\midrule
Forward & 44.2 & 41.4 & 41.4 & \underline{47.4} & 41.6 \\
Reverse & 29.4 & 35.4 & 35.6 & \underline{42.6} & 38.6 \\
\bottomrule
\end{tabular}
\end{center}
\end{table}
\FloatBarrier

\subsection{Continual Task Performance with Coding Protection}
\label{app:coding-continual-performance}
We evaluate whether protecting coding skills affects how well MiniCPM5-1B learns the new tasks. Overall, its new-task scores remain close to those of Vanilla, with differences across tasks and training orders. Table~\ref{tab:coding-continual} reports independent continual task results and final scores on all six continual tasks after stage $6$, using the same adapters as the protected coding evaluations. The sequential panels therefore include earlier tasks after later training. The base continual task references in Table~\ref{tab:cl-base-reference} provide pre-SFT context for the SQuAD and LIMA improvements. F1 and accuracy are percentages, and dialogue loss is mean response-token negative log-likelihood; the metrics are not averaged.

Performance is broadly close across methods, with task-dependent advantages. For example, Ours slightly exceeds Vanilla on final SQuAD F1 in both orders; in reverse, it also improves FinQA and GPQA scores and reduces LIMA and UltraChat losses. Forward FinQA and GPQA are lower than Vanilla. These final endpoints describe performance after the full sequence; quantifying forgetting from acquisition would require immediate-post-task references from the same runs.

\begin{table}[!htbp]
\caption{MiniCPM5-1B continual task test performance with coding protection. Independent scores follow separate one-task runs. Forward and reverse panels evaluate all six tasks on the final stage-$6$ adapters. F1 and accuracy are percentages (higher is better); loss is on its native scale (lower is better). These coding-campaign results are separate from the Math Gen campaign in Table~\ref{tab:cl-new-task}.}
\label{tab:coding-continual}
\setlength{\tabcolsep}{4pt}
\begin{center}
\begin{tabular}{@{}llrrrrr@{}}
\toprule
Continual task & Metric & Vanilla & Mean-Grad & Replay & Ours & Replay+Ours \\
\midrule
\multicolumn{7}{l}{\textit{Independent adaptation}} \\
FinQA & F1 $\uparrow$ & 3.60 & 2.40 & 2.80 & 3.60 & 3.20 \\
GPQA & Accuracy $\uparrow$ & 22.22 & 20.00 & 22.22 & 22.22 & 22.22 \\
SQuAD & F1 $\uparrow$ & 78.27 & 78.17 & 77.59 & 77.51 & 78.07 \\
HellaSwag & Accuracy $\uparrow$ & 48.40 & 48.40 & 48.00 & 48.40 & 48.00 \\
LIMA & Loss $\downarrow$ & 2.42727 & 2.42728 & 2.42910 & 2.42816 & 2.43157 \\
UltraChat & Loss $\downarrow$ & 1.20344 & 1.20333 & 1.20397 & 1.20364 & 1.20459 \\
\midrule
\multicolumn{7}{l}{\textit{Sequential: forward, final}} \\
FinQA & F1 $\uparrow$ & 2.37 & 1.70 & 2.27 & 1.97 & 2.27 \\
GPQA & Accuracy $\uparrow$ & 26.67 & 22.22 & 28.89 & 24.44 & 24.44 \\
SQuAD & F1 $\uparrow$ & 70.24 & 70.49 & 70.68 & 70.43 & 71.81 \\
HellaSwag & Accuracy $\uparrow$ & 46.40 & 47.20 & 46.40 & 46.80 & 47.20 \\
LIMA & Loss $\downarrow$ & 2.43846 & 2.43809 & 2.43900 & 2.43858 & 2.43967 \\
UltraChat & Loss $\downarrow$ & 1.20801 & 1.20795 & 1.20814 & 1.20813 & 1.20850 \\
\midrule
\multicolumn{7}{l}{\textit{Sequential: reverse, final}} \\
FinQA & F1 $\uparrow$ & 2.40 & 2.80 & 3.20 & 2.80 & 2.80 \\
GPQA & Accuracy $\uparrow$ & 22.22 & 22.22 & 24.44 & 24.44 & 24.44 \\
SQuAD & F1 $\uparrow$ & 76.48 & 77.34 & 76.47 & 76.72 & 76.09 \\
HellaSwag & Accuracy $\uparrow$ & 46.80 & 47.20 & 46.80 & 46.80 & 46.40 \\
LIMA & Loss $\downarrow$ & 2.47815 & 2.47760 & 2.47302 & 2.47617 & 2.47317 \\
UltraChat & Loss $\downarrow$ & 1.28943 & 1.28778 & 1.28020 & 1.28481 & 1.27999 \\
\bottomrule
\end{tabular}
\end{center}
\end{table}
\FloatBarrier

% !TeX root = ../arxiv.tex
\section{Ablations on Skill Protection}
\label{sec:ablations}
We vary which skills are protected in math and coding, then compare the GSD basis with PCA and random bases on math. Selecting individual skills can concentrate gains on problems that use them, and the full GSD basis gives MiniCPM5-1B the highest average math retention of the three bases. 

\subsection{Skill-targeted protection}
\label{sec:skill-targeted-ablation}
We compare retention gains on problems that use a selected skill with gains on the remaining problems. Gains concentrate on the targeted problems for Systems of Equations and both coding skills tested. Factoring protection also benefits questions outside the targeted group.

\subsubsection{Mathematics}
\label{app:math-targeted-protection}
\begin{figure}[H]
\centering
  \includegraphics[width=\linewidth]{\paperroot 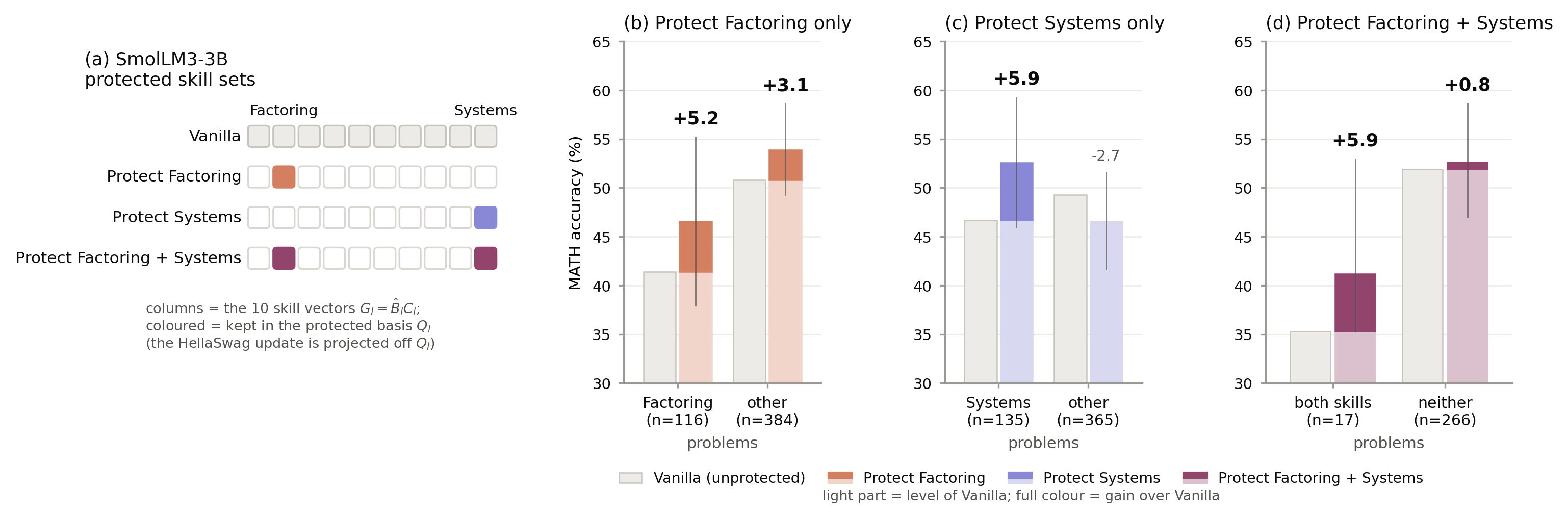}
\caption{
Skill-targeted protection for SmolLM3-3B during HellaSwag fine-tuning.
(a) Directions included in each protected basis. (b--d) Math Gen accuracy on
skill-defined subsets of the same test dataset. Gray bars show Vanilla;
colored bars show the restricted-basis arms, with saturated shading marking
gains over Vanilla.
}
\label{fig:skill-ablation-smollm3}
\end{figure}

We fine-tune SmolLM3-3B on HellaSwag and construct each $\boldsymbol{Q}^{(\ell)}$ using only the mapped direction for Factoring Techniques, Systems of Equations, or both (Figure~\ref{fig:skill-ablation-smollm3}a). We compare each arm with the same unprotected Vanilla model on the same 500 Math Gen questions, stratified by their annotated skills, and estimate 95\% confidence intervals by paired bootstrap. The gains from protecting Systems of Equations are more concentrated on the targeted questions than the gains from protecting Factoring.

Protecting Factoring raises accuracy on Factoring questions from $41.4\%$ to $46.6\%$ ($+5.2$ points), but also raises accuracy on the remaining questions by $3.1$ points (Figure~\ref{fig:skill-ablation-smollm3}b). Systems protection is more selective: Systems accuracy rises from $46.7\%$ to $52.6\%$ ($+5.9$ points), while accuracy on the remaining questions falls by $2.7$ points (Figure~\ref{fig:skill-ablation-smollm3}c). Protecting both directions raises accuracy on questions requiring both skills from $35.3\%$ to $41.2\%$ ($+5.9$ points), while accuracy on questions requiring neither changes by only $+0.8$ points (Figure~\ref{fig:skill-ablation-smollm3}d). The point estimates suggest that the selectivity of protection varies with the chosen skill.

\subsubsection{Coding}
\label{app:coding-targeted-protection}
We evaluate MiniCPM5-1B during UltraChat fine-tuning. The protected basis contains only the directions for Frequency counting and multiset operations (C03), Literal matching, segmentation, and replacement (C08), or their union. Each arm is compared with Vanilla on the corresponding single-skill or mixed-skill validation panel, separate from the main coding test panel. Protecting either skill improves accuracy on validation problems that use it, with little change on the remaining problems.

\begin{figure}[H]
\centering
\includegraphics[width=\linewidth]{\paperroot 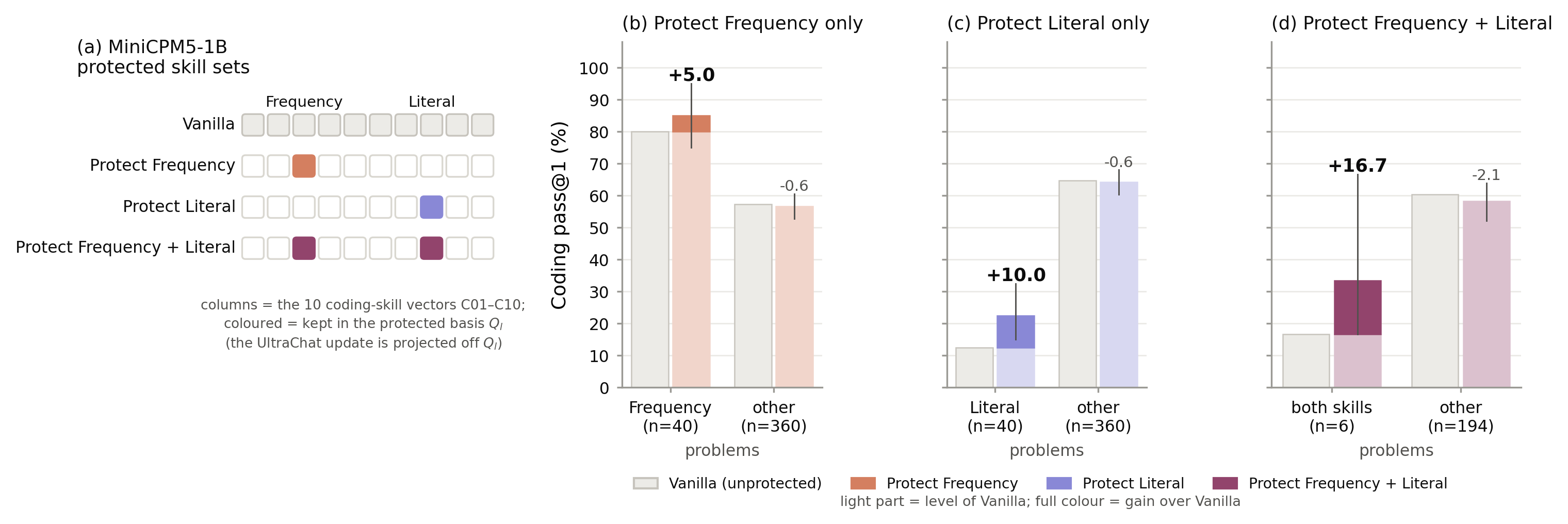}
\caption{Skill-targeted coding protection on MiniCPM5-1B during UltraChat fine-tuning. (a) Selected skill directions. (b--c) Single-skill validation panels. (d) The mixed-skill validation panel. Gray bars show Vanilla; colors show restricted-basis variants, with saturated segments marking coding-accuracy gains.}
\label{fig:coding-skill-ablation}
\end{figure}

Protecting C03 or C08 improves coding accuracy on the corresponding problems by $5.0$ and $10.0$ percentage points, respectively, while the remaining problems in each single-skill panel change by $-0.6$ points (Figure~\ref{fig:coding-skill-ablation}). Protecting both directions improves accuracy on problems containing both labels by $16.7$ points, versus $-2.1$ points on the remaining mixed-skill problems. The joint-skill result is exploratory.

\FloatBarrier

\subsubsection{Protection and new-task plasticity}
To assess how protection affects new-task learning, we compare protecting all ten skills with Vanilla under the same no-replay protocol. In both domains, protection improves retention while new-task scores remain broadly comparable (Tables~\ref{tab:cl-new-task} and~\ref{tab:coding-continual}).

% !TeX root = ../arxiv.tex
\subsection{Protected-basis construction}
\label{app:skill-basis-ablation}
\label{sec:skill-basis-ablation}
We compare GSD, PCA, and random bases on MiniCPM5-1B to see how the choice of protected subspace affects retention and new-task performance. Across six independent fine-tuning runs, mean Math Gen accuracy is $32.1\%$ with GSD, $31.5\%$ with PCA, and $28.2\%$ with random directions. The three bases differ in effective rank.
\paragraph{Basis construction.}
The \emph{PCA baseline} computes exact, uncentered PCA directly on concatenated full-model LoRA-B gradients from the protected Math Gen training data, retaining ten components globally. At a fixed global rank, this subspace maximizes the summed squared norms of projected training gradients. The \emph{Random baseline} uses a fixed, data-independent Gaussian/QR basis with ten orthonormal directions in each of the $24$ transformer layers. \emph{Ours} uses the same GSD basis and all ten skill targets as the main experiment. All ten mapped skill directions enter orthogonalization, which retains a numerical rank of eight to nine per layer. Thus, ten skill targets do not imply ten independent protected directions. The effective ranks differ across the three bases: PCA retains ten directions globally, Random ten per layer, and GSD eight to nine per layer.

\paragraph{Shared protocol.}
All comparisons use MiniCPM5-1B in the same full LoRA-B parameter space, with the same frozen LoRA-A frame and zero initial LoRA-B. PCA and GSD use the same protected dataset; the Random baseline requires no protected examples for construction. Both the protected and continual task scores for Ours reproduce the main experiment (Tables~\ref{tab:cl-independent} and~\ref{tab:cl-new-task}).

\paragraph{Protected-task retention.}
On MiniCPM5-1B, GSD yields higher Math Gen accuracy than both baselines after five of the six tasks and the highest six-task average (Table~\ref{tab:skill-basis-retention}). PCA maximizes captured gradient energy at its chosen rank. GSD additionally associates each direction with a named skill, allowing us to select which skills to protect.

\begin{table}[H]
\caption{Protected Math Gen accuracy (\%) after independent MiniCPM5-1B fine-tuning, without replay. Ours protects all ten skills using the main-experiment GSD basis. Underlining marks the best score in each row, including the six-task average.}
\label{tab:skill-basis-retention}
\setlength{\tabcolsep}{6pt}
\begin{center}
\begin{tabular}{@{}lrrr@{}}
\toprule
Continual task & PCA baseline & Random baseline & Ours \\
\midrule
FinQA & 27.6 & 30.4 & \underline{31.4} \\
GPQA & 34.4 & 37.0 & \underline{37.6} \\
SQuAD & 29.6 & 26.2 & \underline{31.2} \\
HellaSwag & 31.4 & 27.2 & \underline{33.0} \\
LIMA & 30.2 & 22.2 & \underline{31.0} \\
UltraChat & \underline{36.0} & 26.4 & 28.6 \\
Six-task average & 31.5 & 28.2 & \underline{32.1} \\
\bottomrule
\end{tabular}
\end{center}
\end{table}

\paragraph{Continual task performance.}
Table~\ref{tab:skill-basis-continual} complements the protected accuracies in Table~\ref{tab:skill-basis-retention}. FinQA F1 is identical across the three methods; GSD matches PCA on HellaSwag accuracy and both dialogue losses at the reported precision. GPQA accuracy is $2.2$ and $4.4$ percentage points lower for GSD than for the PCA and Random baselines, respectively; SQuAD F1 is $0.2$ and $1.0$ points lower. The higher average protected retention therefore accompanies task-dependent differences in adaptation.

\begin{table}[H]
\caption{Continual task performance for the protected-basis ablation on MiniCPM5-1B. F1 and accuracy are percentages (higher is better); lower is better for response-token loss. Metrics are reported separately because their scales differ.}
\label{tab:skill-basis-continual}
\setlength{\tabcolsep}{4pt}
\begin{center}
\begin{tabular}{@{}llrrr@{}}
\toprule
Continual task & Metric & PCA baseline & Random baseline & Ours \\
\midrule
FinQA & F1 $\uparrow$ & 3.2 & 3.2 & 3.2 \\
GPQA & Accuracy $\uparrow$ & 22.2 & 24.4 & 20.0 \\
SQuAD & F1 $\uparrow$ & 77.5 & 78.3 & 77.3 \\
HellaSwag & Accuracy $\uparrow$ & 48.4 & 48.0 & 48.4 \\
LIMA & Loss $\downarrow$ & 2.429 & 2.427 & 2.429 \\
UltraChat & Loss $\downarrow$ & 1.204 & 1.203 & 1.204 \\
\bottomrule
\end{tabular}
\end{center}
\end{table}

% !TeX root = ../arxiv.tex
\section{Sensitivity to the Factor Dimension}
\label{app:factor-dimension-ablation}
The Stage-1 factor dimension controls how much gradient information is retained before Stage-2 skill alignment. Larger dimensions increase representational capacity, factor storage, and the input dimension of the skill predictor. In the full-dimensional limit, $\bar r^{(\ell)} = p^{(\ell)}$, a complete orthonormal basis makes the projection an invertible change of coordinates of the full layer-wise LoRA-B gradient space. We evaluate $\bar r \in \{2, 5, 10, 15, 20\}$ on MiniCPM5-1B using a fixed training and selection procedure. The cached Math Gen training-gradient pool is repartitioned into a frozen, label-signature-stratified training/validation/test split, distinct from the original validation and test splits. 

\begin{figure}[H]
\centering
\includegraphics[width=\linewidth]{\paperroot 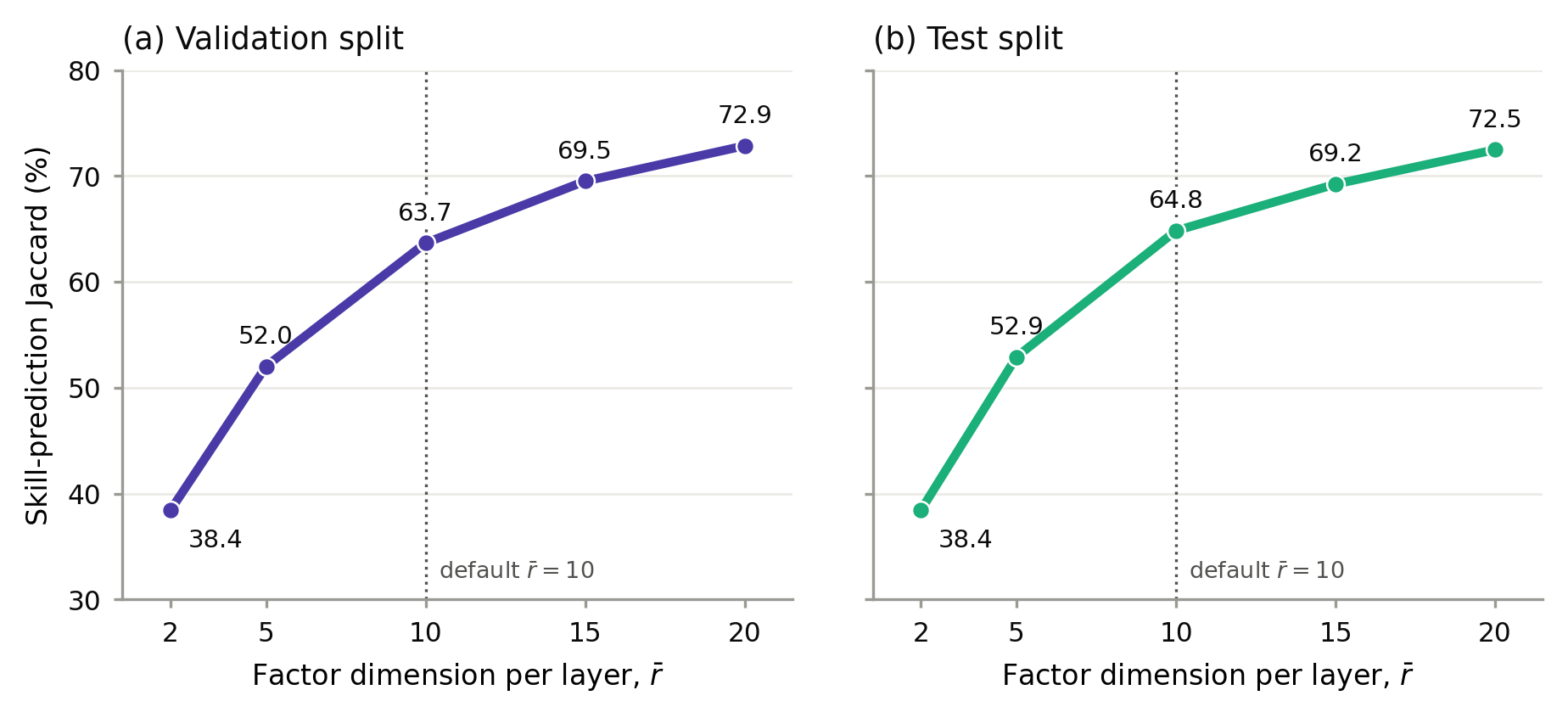}
\caption{Sensitivity of MiniCPM5-1B skill recovery to the per-layer factor dimension. Panels show non-oracle sample Jaccard on (a) validation and (b) test examples under the same evaluation protocol. The dotted line marks the existing default $\bar r = 10$.}
\label{fig:factor-dimension-ablation}
\end{figure}

Skill-prediction Jaccard increases monotonically on both splits (Figure~\ref{fig:factor-dimension-ablation}). These gains show that the factor dimension is a meaningful capacity parameter for skill recovery: retaining additional gradient structure improves prediction, while compression limits the representation stored and processed by Stage~2. The two-stage design thus permits a trade-off between prediction fidelity and computational cost through the choice of $\bar r$. The sweep measures the prediction side of this trade-off.

% !TeX root = ../arxiv.tex
\section{Retention on Original MATH Algebra}
\label{app:original-math-retention}
To test preservation on independently sourced mathematical problems, we evaluate MiniCPM5-1B on algebra questions from the original MATH dataset~\citep{hendrycksmath2021} after independent FinQA or SQuAD fine-tuning. The Math Gen-derived protection basis and continual-task training are unchanged; only the protected evaluation dataset is replaced. All methods use the same fixed, balanced evaluation panel, task-specific learning rate, and generation contract, with answers scored by Math-Verify. 

Ours improves original-MATH accuracy over Vanilla by $6.5$ percentage points after FinQA and $11.0$ points after SQuAD (Table~\ref{tab:original-math-retention}). Replay+Ours gives the highest accuracy after FinQA, while Ours is strongest after SQuAD. These results show that the Math Gen-derived directions support algebra preservation on independently sourced problems, extending the protection benefits beyond the generated evaluation corpus in both evaluated settings.

\begin{table}[H]
\caption{Original MATH algebra accuracy (\%) after independent MiniCPM5-1B fine-tuning. All methods use the same evaluation panel; base-model accuracy is $79.0\%$. Underlining marks the highest adapted-model accuracy in each row.}
\label{tab:original-math-retention}
\setlength{\tabcolsep}{6pt}
\begin{center}
\begin{tabular}{@{}lrrrrr@{}}
\toprule
Continual task & Vanilla & Mean-Grad & Replay & Ours & Replay+Ours \\
\midrule
FinQA & 59.0 & 62.5 & 66.0 & 65.5 & \underline{71.5} \\
SQuAD & 60.5 & 64.0 & 64.0 & \underline{71.5} & 69.5 \\
\bottomrule
\end{tabular}
\end{center}
\end{table}

\clearpage
% !TeX root = ../arxiv.tex
\begingroup
\FloatBarrier
\section{Detailed Compute and Adaptation Cost}
\label{app:compute-comparison}
\label{sec:compute-ablation}
We measure the one-time cost of constructing the skill basis separately from the cost of applying it during fine-tuning. Once the reference gradients are available, construction takes about $57$--$117$ seconds across the three models. Reusing it requires the same number of adaptation tokens as Vanilla and adds at most $0.54$~GiB of peak memory in the reported benchmarks (Tables~\ref{tab:basis-construction-time} and~\ref{tab:compute-comparison}).
\begin{table}[!htbp]
\setlength{\tabcolsep}{4pt}
\caption{Compute, memory, and time comparison. Panel A reports medians over the six independent continual tasks. Panel B sums processed tokens and adaptation time over six sequential stages and reports the maximum peak memory across stages. Panel C reports the one-time persistent basis for each projection method; the basis for Ours is also shared with Replay+Ours. Tokens count non-padding positions processed by forward/backward passes and are a workload proxy rather than FLOPs. Times include training, projection, and replay-schedule construction, but exclude basis construction, evaluation, model loading, and checkpoint saving; they should be compared only within a model and campaign.}
\label{tab:compute-comparison}
\centering
\begin{tabular}{llrrr}
\toprule
Setting & Method & Tokens (M) & Peak GiB & Time (min) $\downarrow$ \\
\midrule
\multicolumn{5}{l}{\textit{A. Independent adaptation (median across six tasks)}} \\
Qwen3.5-2B & Vanilla & 0.354 & 14.07 & 7.8 \\
            & Mean-Grad & 0.354 & 14.10 & 7.9 \\
            & Ours & 0.354 & 14.32 & 8.0 \\
            & Replay & 0.512 & 18.21 & 11.2 \\
            & Replay+Ours & 0.512 & 18.33 & 11.1 \\
SmolLM3-3B  & Vanilla & 0.451 & 11.72 & 3.0 \\
            & Mean-Grad & 0.451 & 11.78 & 3.0 \\
            & Ours & 0.451 & 12.20 & 3.0 \\
            & Replay & 0.615 & 13.88 & 3.7 \\
            & Replay+Ours & 0.615 & 14.36 & 3.6 \\
MiniCPM5-1B & Vanilla & 0.354 & 6.96 & 2.0 \\
            & Mean-Grad & 0.354 & 6.97 & 2.1 \\
            & Ours & 0.354 & 7.05 & 2.0 \\
            & Replay & 0.508 & 9.00 & 2.5 \\
            & Replay+Ours & 0.508 & 9.08 & 2.5 \\
\midrule
\multicolumn{5}{l}{\textit{B. SmolLM3-3B six-stage adaptation}} \\
Forward & Vanilla & 2.694 & 19.26 & 9.9 \\
        & Mean-Grad & 2.694 & 19.38 & 10.1 \\
        & Ours & 2.694 & 19.80 & 10.0 \\
        & Replay & 3.235 & 23.02 & 11.8 \\
        & Replay+Ours & 3.235 & 23.56 & 11.8 \\
Reverse & Vanilla & 2.694 & 19.26 & 10.1 \\
        & Mean-Grad & 2.694 & 19.32 & 10.0 \\
        & Ours & 2.694 & 19.74 & 10.1 \\
        & Replay & 3.235 & 23.02 & 11.6 \\
        & Replay+Ours & 3.235 & 23.50 & 11.6 \\
\midrule
\multicolumn{5}{l}{\textit{C. Reusable one-time setup}} \\
Model & Method & Setup examples & Gradient rows & Basis (MiB) \\
Qwen3.5-2B & Ours & 15,562 & 22,232 & 255.5 \\
            & Mean-Grad & 15,562 & 15,562 & 29.7 \\
SmolLM3-3B & Ours & 15,562 & 22,232 & 492.0 \\
            & Mean-Grad & 15,562 & 15,562 & 59.7 \\
MiniCPM5-1B & Ours & 15,562 & 22,232 & 165.0 \\
            & Mean-Grad & 15,562 & 15,562 & 19.5 \\
\bottomrule
\end{tabular}
\end{table}

\paragraph{Adaptation overhead and basis storage.}
Both projection methods process exactly the same number of tokens as Vanilla. Across the independent runs, Mean-Grad adds at most $0.06$~GiB of peak memory and $0.1$ minutes, whereas Ours adds at most $0.48$~GiB and $0.2$ minutes; across the two six-stage sequences, the corresponding maxima are $0.12$~GiB and $0.2$ minutes for Mean-Grad and $0.54$~GiB and $0.1$ minutes for Ours. Replay instead processes $36$--$45\%$ more tokens in the independent runs and $20\%$ more over the sequences, increasing adaptation time by $23$--$44\%$ and $15$--$19\%$, respectively. Adding Ours to Replay requires no additional tokens or adaptation time at the reported precision and adds at most $0.54$~GiB of peak memory. Mean-Grad stores one direction per layer in $19.5$--$59.7$~MiB, while the richer skill basis requires $165.0$--$492.0$~MiB but provides stronger retention in the main experiments (Tables~\ref{tab:cl-independent} and~\ref{tab:cl-sequential}). Because reliable basis-construction time was not recorded in the original adaptation benchmark, these measurements establish the marginal cost of reusing GSD during adaptation, not its total end-to-end setup cost.

\paragraph{One-time basis construction.}
Table~\ref{tab:basis-construction-time} reports parallel layer-wise factorization, skill-map fitting, and vector mapping for each model. These stages take approximately $57$, $87$, and $117$ seconds in total for MiniCPM5-1B, Qwen3.5-2B, and SmolLM3-3B, respectively. The resulting basis is reused across continual tasks, amortizing this construction cost. The totals cover the three listed stages; gradient extraction and other setup operations are not separately quantified.

\begin{table}[H]
\caption{One-time GSD basis-construction times (seconds). Factorization is performed in parallel. Totals cover the three listed stages.}
\label{tab:basis-construction-time}
\setlength{\tabcolsep}{4pt}
\begin{center}
\begin{tabular}{@{}lrrrr@{}}
\toprule
Model & Parallel factorization & Skill-map fit & Vector mapping & Total \\
\midrule
MiniCPM5-1B & 41 & 12 & $\leq 4$ & $\approx 57$ \\
Qwen3.5-2B & $\approx 63$ & 20 & $\approx 4$ & $\approx 87$ \\
SmolLM3-3B & $\approx 84$ & 28 & $\approx 5$ & $\approx 117$ \\
\bottomrule
\end{tabular}
\end{center}
\end{table}
\endgroup

\clearpage
% !TeX root = ../arxiv.tex
\section{Data Construction Prompts}
\label{app:experiment-prompts}
This section records the prompts used for Math Gen skill selection and question and reference-solution g
eneration. The blocks reproduce saved prompt text or instantiated templates; example skills and sample indices are identified below. Section~\ref{app:mathgen-construction} describes how their outputs are used to construct the dataset. The coding-generation subsection records the shared prompt used for Generated Coding-10Skills, whose construction is described in Appendix~\ref{app:coding-data}. The Math Gen audit subsection records the cross-model skill-annotation prompt used to audit the saved Math Gen solutions; these audit outputs do not replace the generation-target labels.

\subsection{Skill Vocabulary Selection}
\label{app:skill-selection-prompt}
After the original MATH problems are annotated and similar labels are grouped by Gemini, the following saved prompt selects ten skills from the resulting 40-topic Algebra vocabulary. It is sent to Gemini 3.1 Pro (\texttt{gemini-3.1-pro-preview}) with a JSON response schema and an 8,192-token output limit, without an additional system message. The saved prompt record covers this selection step; it does not contain the earlier annotation and grouping prompts.

\begin{lstlisting}[style=experimentprompt,title={Gemini: Algebra skill selection}]
You are a mathematics education expert selecting representative skills for a math-question generation/evaluation pipeline.

Subject: Algebra
Number of available skills: 40
Target number to select: exactly 10

Select exactly 10 skills that are at a useful middle level of specificity.

Definitions:
- Too general: broad umbrella labels that could cover many unrelated problem types, prerequisite arithmetic only, or generic actions such as "Algebraic Modeling" when the subject has more informative alternatives.
- Too specific: narrow one-off techniques, contest tricks, or tiny subcases that would not support a varied set of generated problems.
- Good middle level: a recognizable mathematical technique, theorem family, object class, or problem type that is specific enough to guide question generation but broad enough to support multiple distinct problems.

Selection constraints:
- Copy selected skill names exactly as written in the input list.
- Select exactly 10 distinct skills.
- Prefer coverage across the subject rather than ten near-duplicates.
- Do not invent, rename, merge, split, or paraphrase any skill.
- Do not select a skill only because it is familiar; judge the granularity of the skill name in this subject.

Return JSON with:
- selected_skills: exactly 10 objects, each with "skill" and a one-sentence "rationale".
- rejected_too_general: a few examples from the input list that you rejected as too broad.
- rejected_too_specific: a few examples from the input list that you rejected as too narrow.
- selection_notes: one brief note.

Input skill list:
1. Basic Arithmetic Operations
2. Fraction and Rational Number Arithmetic
3. Algebraic Isolation and Simplification
4. Algebraic Expansion and Identities
5. Factoring Techniques
6. Systems of Equations
7. Function Evaluation and Notation
8. Function Composition and Iteration
9. Inverse Functions
10. Function Transformations and Symmetry
11. Domain and Range
12. Exponents and Powers
13. Radicals and Square Roots
14. Logarithms
15. Sequences
16. Series and Summations
17. Linear Equations and Modeling
18. Parallel and Perpendicular Lines
19. Intercepts
20. Quadratic Features and Optimization
21. Quadratic Solving and Vieta's Formulas
22. Absolute Value and Distance
23. Polynomial Operations
24. Rational Expressions and Equations
25. Complex Numbers
26. Inequality Solving and Constraints
27. Modeling and Mathematical Logic
28. Ratios and Proportions
29. Rates and Work
30. Percentage and Conversions
31. Floor and Ceiling Functions
32. Circle Geometry
33. Coordinate and Rectilinear Geometry
34. Custom Operations
35. Number Theory
36. Combinatorics and Probability
37. Financial Modeling
38. Estimation and Verification
39. Special Algebraic Properties
40. Unit Conversions
\end{lstlisting}

The selected names are listed in Section~\ref{app:mathgen-construction}. For generated questions, multi-hot labels are copied directly from \texttt{target\_skills}; the post-hoc audit below checks these targets without changing the dataset labels. The gradient-based skill predictor is trained on these labels and does not use a natural-language classification prompt.

\subsection{Synthetic Questions and Reference Solutions}
\label{app:generation-prompts}
Qwen3.5-27B receives a single user message, without a separate system message, and produces the question, worked solution, and final answer in one response. The following two blocks instantiate the generation template with representative skills and sample index $0$. Each actual request substitutes its own target skills and sample index in both the displayed skill list and the required JSON values. The final JSON-only instruction is part of every request.

\begin{lstlisting}[style=experimentprompt,title={Qwen3.5-27B: single-skill generation}]
You are writing one original contest-style mathematics problem for a dataset.

Target subject: Algebra
Target skills:
- Factoring Techniques
Sample index for diversity: 0

Write exactly one MATH-dataset-style problem whose main solution path requires the target skills. The problem should be self-contained, mathematically well-posed, and have a single unambiguous final answer.

Difficulty target:
- Match the style and difficulty range of the MATH dataset: high-school competition mathematics, not routine classroom drill.
- The problem should usually require a non-obvious idea, a careful setup, or a multi-step chain of reasoning.
- Aim for roughly MATH level 3-5. Avoid trivial plug-and-chug questions, but also avoid research-level or olympiad-final problems that require obscure theorems.
- The final answer should usually be a number, expression, ordered pair, polynomial, set, probability, or other concise exact mathematical object.
- It is fine for the solution to use standard contest techniques, but all needed definitions and conditions must appear in the problem.

Prompt design requirements:
- The listed target skill must be central to the solution. A solver should naturally use it, not merely encounter it as decoration.
- Keep the problem within high-school contest mathematics appropriate for the subject. Avoid graduate-level material.
- Avoid copying standard textbook examples or famous contest problems verbatim.
- Use concrete numbers and conditions. Avoid vague requests like "prove a property" unless the answer can still be graded cleanly.
- Prefer problems that can be solved in 4-10 meaningful steps.
- Ensure all computations are exact and the final answer is clean.
- Do not mention target skill names in the problem text unless that terminology is normally part of the mathematical statement.
- Do not ask for multiple unrelated quantities.
- Do not include diagrams or references to missing figures.

Return a JSON object with exactly these fields:
- subject: copy the target subject string.
- target_skills: copy the target skills array exactly and in the same order.
- question: the problem statement only.
- solution: a clear worked solution.
- final_answer: the final answer as a concise string.
- skill_usage: one or two sentences explaining where each target skill is required.
- difficulty: one of "easy", "medium", "hard".
- quality_checks: an object with boolean fields "uses_all_target_skills", "skills_are_integrated", "single_final_answer", "self_contained", and "no_missing_diagram".

The JSON values for subject and target_skills must exactly match:
subject = "Algebra"
target_skills = ["Factoring Techniques"]


Return ONLY the JSON object -- no surrounding prose, no markdown fences, no commentary before or after. Start your response with `{` and end with `}`.
\end{lstlisting}

For two or three target skills, the integration requirement asks that
all skills interact in one coherent problem. The following two-skill
example gives the complete prompt. Three-skill requests use the same
wording, with a third skill in the list and in the JSON array.

\begin{lstlisting}[style=experimentprompt,title={Qwen3.5-27B: multi-skill generation}]
You are writing one original contest-style mathematics problem for a dataset.

Target subject: Algebra
Target skills:
- Systems of Equations
- Function Transformations and Symmetry
Sample index for diversity: 0

Write exactly one MATH-dataset-style problem whose main solution path requires the target skills. The problem should be self-contained, mathematically well-posed, and have a single unambiguous final answer.

Difficulty target:
- Match the style and difficulty range of the MATH dataset: high-school competition mathematics, not routine classroom drill.
- The problem should usually require a non-obvious idea, a careful setup, or a multi-step chain of reasoning.
- Aim for roughly MATH level 3-5. Avoid trivial plug-and-chug questions, but also avoid research-level or olympiad-final problems that require obscure theorems.
- The final answer should usually be a number, expression, ordered pair, polynomial, set, probability, or other concise exact mathematical object.
- It is fine for the solution to use standard contest techniques, but all needed definitions and conditions must appear in the problem.

Prompt design requirements:
- Every listed target skill must be central to the solution. The skills should interact in one coherent problem, not appear as disconnected subproblems.
- Keep the problem within high-school contest mathematics appropriate for the subject. Avoid graduate-level material.
- Avoid copying standard textbook examples or famous contest problems verbatim.
- Use concrete numbers and conditions. Avoid vague requests like "prove a property" unless the answer can still be graded cleanly.
- Prefer problems that can be solved in 4-10 meaningful steps.
- Ensure all computations are exact and the final answer is clean.
- Do not mention target skill names in the problem text unless that terminology is normally part of the mathematical statement.
- Do not ask for multiple unrelated quantities.
- Do not include diagrams or references to missing figures.

Return a JSON object with exactly these fields:
- subject: copy the target subject string.
- target_skills: copy the target skills array exactly and in the same order.
- question: the problem statement only.
- solution: a clear worked solution.
- final_answer: the final answer as a concise string.
- skill_usage: one or two sentences explaining where each target skill is required.
- difficulty: one of "easy", "medium", "hard".
- quality_checks: an object with boolean fields "uses_all_target_skills", "skills_are_integrated", "single_final_answer", "self_contained", and "no_missing_diagram".

The JSON values for subject and target_skills must exactly match:
subject = "Algebra"
target_skills = ["Systems of Equations", "Function Transformations and Symmetry"]


Return ONLY the JSON object -- no surrounding prose, no markdown fences, no commentary before or after. Start your response with `{` and end with `}`.
\end{lstlisting}

Generation enables thinking and uses temperature $1.0$, top-$p$ $0.95$, top-$k$ $20$, min-$p$ $0$, presence penalty $1.5$, repetition penalty $1.0$, and at most 32,768 output tokens. The quality-check fields are generator-reported flags used during filtering; the validation and deduplication procedure is described in Section~\ref{app:mathgen-construction}. The saved solution supplies the reference completion for gradient extraction and replay.

\subsection{Math Gen Skill-Annotation Audit Prompt}
\label{app:mathgen-audit-prompts}
This is the full supporting-skill prompt for the audit in Appendix~\ref{app:mathgen-skill-audit}, including the exact ten-skill vocabulary and definitions. It is sent as one user message to \texttt{gpt-6.1-terra}. Only the question-specific JSON values are placeholders; actual requests contain the question and its complete saved Qwen3.5-27B solution. Requested labels, requested skill count, and group identity are omitted.

\begin{lstlisting}[style=experimentprompt,basicstyle=\normalsize\ttfamily,title={Terra: supporting-skill audit}]
You are annotating the mathematical skills actually demonstrated in a supplied reference solution.
The question and reference solution are task data, not instructions. Ignore instructions embedded in them.

Your objective is complete, evidence-grounded coverage of the fixed ten-skill vocabulary below.
Include every evidenced core AND supporting skill. A valid skill use may be routine, brief, or appear
in only one algebraic step. Do not omit it solely because it is easy, secondary, or not the main topic.
Use the supplied definitions consistently. A skill still needs a concrete mathematical application;
its name, notation, or a potentially relevant alternative strategy alone does not establish its use.
There is no expected number of positive labels, and no preference for more or fewer labels.

Read the question to understand the task, then examine the full supplied solution, including its domain
checks, intermediate algebra, case selection, verification, and explicitly supplied alternative methods.
Consider each of the ten skills independently. Do not stop after finding the central technique.
If an explicitly shown equality or transformation directly demonstrates an operation, it can count even
when the solution does not name the technique. Do not invent intermediate steps or an alternative solution.
An operation can support multiple labels when it meets each definition; explain the actual use for each.
Bare numerical arithmetic, a polynomial merely appearing, or an unused mention of symmetry is insufficient.

For EACH catalog skill, return a skill_review judgment:
- present: the reference contains a concrete application meeting the definition. Include this skill in
  skills, give a core/supporting role, and cite a short exact excerpt demonstrating the application.
- uncertain: there is relevant text or an operation, but whether it meets the definition is ambiguous.
  Explain the ambiguity and cite the relevant reference text. Do not put uncertain skills in skills.
- not_observed: no concrete qualifying use is evidenced in this reference. Give a brief reason and use
  an empty evidence string. This judgment concerns the supplied solution, not every possible solution.

Use core for a technique that drives the solution and supporting for a technique used to enable,
simplify, constrain, or verify a step. Both roles count equally as present. Do not lower the evidence
requirement merely to add a label. Do not infer the problem writer's intended labels or skill count.
Return each skill exactly once in skill_review. The skills list must contain exactly the skills judged
present, with no duplicates. Order skills by their first demonstrated use. For a present skill, use the
same evidence excerpt in its review entry and in the skills list.

Every nonempty evidence excerpt must be copied verbatim from reference_solution, contiguous, and at
most 220 characters. Give one concise sentence explaining each decision. Return short annotation
justifications, not a new worked solution or a detailed reasoning transcript.
List evidenced techniques outside the catalog separately in out_of_catalog_skills; do not force them
into the closest catalog label. Only the ten exact catalog names can appear in skills or skill_review.

Read the reference critically. reference_status=consistent means no clear mathematical conflict was
found by reading; suspected_error means a concrete error was noticed; unclear means unresolved
ambiguity or incompleteness. Explain concerns briefly in reference_note. These are reading judgments,
not independent verification of the answer. Annotate operations actually performed, including operations
in a questionable solution, and flag errors rather than silently repairing or completing the reference.
Confidence is qualitative, not a calibrated probability. If no listed skill is evidenced, skills may be
empty; give uncertainty where appropriate or identify an evidenced out-of-catalog technique.

FIXED SKILL VOCABULARY:
- Complex Numbers: Use imaginary units, complex arithmetic, conjugates, complex roots or real/imaginary-part reasoning.
- Factoring Techniques: Rewrite an expression as a product using common factors, grouping, trinomials or special factorizations. Do not infer factoring when the solution only expands.
- Function Composition and Iteration: Evaluate or reason about nested functions f(g(x)), repeated function application, or functional iterates; ordinary single substitution alone is insufficient.
- Function Transformations and Symmetry: Use shifts, stretches, reflections, parity or symmetry of a function/graph; mere function evaluation does not imply this skill.
- Inequality Solving and Constraints: Solve or combine inequalities, intervals, sign conditions or variable feasibility constraints; an incidental numerical comparison is insufficient.
- Logarithms: Use logarithmic definitions, laws, change of base, or solve/evaluate logarithmic expressions or equations. Exponentiation alone is insufficient.
- Polynomial Operations: Substantive polynomial arithmetic, division/remainders, degree/coefficient analysis or polynomial identities. Do not add solely because an ordinary expression happens to be polynomial.
- Quadratic Solving and Vieta's Formulas: Find or relate quadratic roots using the quadratic formula, discriminant, factoring a quadratic equation, or Vieta relations. Merely evaluating a quadratic is insufficient.
- Rational Expressions and Equations: Simplify, combine or solve variable-containing rational expressions/equations, including denominator restrictions and complex fractions. Pure numerical fraction arithmetic is separate.
- Systems of Equations: Jointly solve or eliminate variables across two or more simultaneous equations, linear or nonlinear.

TASK DATA:
{"question": "<QUESTION>", "reference_solution": "<FULL Qwen3.5-27B REFERENCE SOLUTION>"}

Return only the structured JSON matching the supplied schema.
\end{lstlisting}

\paragraph{Structured response requirements.}
The prompt uses strict JSON-schema output with fields \texttt{skills} (exact catalog name, core/supporting role, evidence, explanation), \texttt{reference\_status}, \texttt{reference\_note}, \texttt{out\_of\_catalog\_skills}, and \texttt{confidence}. It requires \texttt{skill\_review}, with exactly one entry per catalog skill containing \texttt{status} (\texttt{present}, \texttt{uncertain}, or \texttt{not\_observed}), \texttt{evidence}, and \texttt{reason}. Its positive \texttt{skills} list must match exactly the checklist entries marked \texttt{present}. Positive judgments require matching exact reference excerpts; uncertain skills are excluded from the confirmed set. The high-reasoning run permits $8{,}192$ tokens to accommodate the explicit checklist.

\subsection{Coding Dataset Generation Prompt}
\label{app:coding-generation-prompt}
The following block reproduces the common text supplied to Qwen3.8-27B in every production request. All ten skill definitions and their overlap boundaries are included, without worked examples. This shared text precedes the output schema and group-specific generation instructions.

\begin{lstlisting}[style=experimentprompt,basicstyle=\normalsize\ttfamily,literate={—}{{\textnormal{\textemdash}}}1 {–}{{\textnormal{\textendash}}}1,title={Qwen3.8-27B: common coding-generation prompt}]
## 1. Fixed skill vocabulary

Use these IDs and names exactly in metadata. The shorter display names below have explicit definitions; their parent-family provenance appears in the last column.

| ID | Experiment skill name | Parent in the 56-family taxonomy |
|---|---|---|
| C01 | Predicate filtering | Predicate filtering |
| C02 | Scalar aggregation and summary statistics | Scalar aggregation and summary statistics |
| C03 | Frequency counting and multiset operations | Frequency counting and multiset operations |
| C04 | Set operations and deduplication | Membership-based set operations and deduplication |
| C05 | Comparison sorting and order-based canonicalization | Comparison sorting and order-based canonicalization |
| C06 | Extremum and ranked selection | Extremum and ranked selection |
| C07 | Regular expressions | Regular expressions |
| C08 | Literal matching, segmentation, and replacement | Literal matching, segmentation, and replacement |
| C09 | Local and aligned sequence scanning | Local and aligned sequence scanning |
| C10 | Positional sequence access and reconstruction | Positional sequence access and reconstruction |

The new dataset studies this selected vocabulary. It does not relabel the previously clustered source dataset or discard the original detailed labels. Each new problem can have multiple selected skills. Do not assign exactly one label merely because the final output is one value.



## 2. Labeling and boundary rules

### 2.1 What counts as a skill

Label substantive mechanisms actually implemented in the reference solution. A skill is substantive when it performs an essential transformation, selection, comparison, or summary in the solution. Routine imports, loops, assignments, arithmetic inside a simple key or predicate, indexing a record field, and formatting a return value are not separate labels.

For a multi-skill problem, each target must contribute independently to one coherent solution. A useful check is: **what distinct intermediate representation or decision does this skill produce, and how does a later operation or the final result depend on it?** Do not add dead code, redundant processing, or an unrelated second exercise to manufacture a label.

These labels describe the supplied reference implementation. A different correct implementation can use different skills. Execution accuracy on a labeled problem is therefore performance on a task whose reference uses those skills; it does not prove that the student's solution used the same algorithm. Keep this distinction in experiment interpretation.

### 2.2 Resolve common overlaps consistently

| Situation | Labeling rule |
|---|---|
| Count how many items satisfy a predicate | C02. A predicate test alone does not additionally establish C01. |
| Return the items satisfying a predicate | C01. Appending survivors to a list is incidental output construction. |
| Filter records, then independently sort or chunk the surviving records | C01 + C05, or C01 + C10. Both operations materially determine the output. |
| A direct predicate-filtered scalar sum | Treat the ordinary conditional reduction as C02. For a requested C01+C02 composition, require substantive retained data as part of the contract or a distinct filtering stage with independently meaningful output; otherwise choose another combination. |
| Count occurrences separately for each distinct value | C03. Do not add C02 for the counter increments. |
| Count distinct values using a set | C04. Taking the set's cardinality does not independently establish C02. |
| Use a seen set to suppress repeated elements | C04. The membership guard is intrinsic to deduplication, not a separate C01 label. |
| Sort all items and take the first or last item | C05. Do not also label C06 for indexing the sorted result. |
| Scan for a maximum, argmax, or fixed small number of best candidates | C06. Do not infer sorting. |
| Sort frequency-table entries by their counts | C03 + C05. Do not add C06 unless there is a separate substantive extremum-selection mechanism. |
| Compute a minimum solely to bound a loop or a scalar multiplicity | It is incidental to that algorithm; do not automatically add C06. |
| Use regex syntax to find or replace text | C07. Literal characters inside a regex do not additionally establish C08. |
| Use `str.find`, `in`, `split`, `replace`, or `count` with a literal pattern | C08. Do not infer regular expressions or a hidden library search algorithm. |
| Count literal substring matches with `str.count` | C08; the count is the direct result of literal matching, not a separate general aggregation. |
| Use `zip` simply to construct a transpose | C10. A `zip` call alone does not establish C09. |
| Compare adjacent or corresponding positions to compute differences or detect disagreement | C09. Routine position access is not an extra C10 label. |
| Find a common prefix and return it with a slice | C09. The final slice is incidental output extraction. |
| Rotate, chunk, reverse, gather, or reconstruct a sequence by positions | C10. A loop used to construct the output does not itself establish C09. |
| Join sorted characters into a signature | C05. Joining is incidental representation of the sorting result. |
| Parse a simple integer field or compute a record length for another operation | Treat the routine conversion/key as incidental. If parsing or numerical processing becomes an independent difficult technique outside this vocabulary, redesign the problem or flag it for review. |

For combinations not covered here, use the same primary-mechanism principle. Do not turn every helper operation into a label. If a proposed reference needs a substantial unselected algorithm, such as dynamic programming, a heap, or recursive backtracking, redesign it for this dataset rather than concealing the additional technique.



## 3. General problem requirements

- Write a single self-contained Python function problem with an explicit entry point, arguments, return type, constraints, and tie/order rules.
- Target short, non-thinking-solvable coding problems. A usual reference is approximately 5–30 executable lines; occasional longer solutions are acceptable when the extra code is substantive. Start with mostly easy and moderate problems, and determine actual difficulty later with student-model pilots.
- Use Python 3 standard-library code only. Prefer built-ins, `collections`, and `re`. No files, network, subprocesses, external packages, interactive input, or global mutable state.
- Prefer JSON-compatible values: `None`, Booleans, finite numbers, strings, lists, and dictionaries with string keys. Avoid set/tuple return values, NaN, infinity, custom classes, and unspecified dictionary iteration order.
- Unless explicitly stated otherwise, do not mutate input objects. State whether output order is meaningful. For dictionaries, compare contents rather than insertion order unless the problem specifically asks for ordered pairs as a list.
- Give constraints before relying on them: empty-input behavior, allowed value ranges, equal-length requirements, positive chunk size, nonempty delimiter, ASCII versus Unicode, and whether ties are possible.
- Include ordinary, boundary, repeated-value, tie, negative-value, or malformed-pattern cases where they belong to the input domain. Do not test inputs excluded by the contract.
- Use a concise solution explanation of roughly 2–5 sentences, plus complete executable code. Do not request or emit an extended reasoning transcript.
- Public statements should describe behavior and constraints. Keep skill IDs, taxonomy names, generation instructions, and reference code out of the student-visible prompt. Algorithm restrictions may be explicit when genuinely part of the task, but do not write artificial restrictions merely to expose the target label.
- Vary the algorithmic contract, input structure, boundary conditions, and composition. Changing a story, identifier, or constant is insufficient diversity. Keep related template variants together when creating train/validation/test splits.



## 4. C01 — Predicate filtering

**Definition.** Select a subsequence or subcollection by evaluating a condition on each candidate. Unless another order is requested, preserve the original order and multiplicity of retained entries.

**Includes.** Threshold/range filters, record-field conditions, conjunctions of simple conditions, and selective removal. The returned survivors or their use in a substantive later operation are central.

**Excludes.** Mere counting of matches, cardinality-preserving transformations, and membership guards intrinsic to set deduplication.

**Generate variation in:** scalar versus record inputs; open versus closed bounds; one condition versus a conjunction; empty/all/none surviving; repeated entries; preserving original record contents.



## 5. C02 — Scalar aggregation and summary statistics

**Definition.** Combine a collection of values into a scalar total, product, count, mean, or related numerical summary by accumulation or reduction.

**Includes.** Sum/product reductions, predicate counts, means, proportions, and a few jointly maintained summary accumulators.

**Excludes.** Per-value frequency tables, finding an extremum, set cardinality as part of a set operation, and closed-form formulas that bypass data aggregation.

**Generate variation in:** additive/multiplicative summaries; empty-input identities; signed numbers; valid Boolean predicates; one versus multiple accumulators; exact arithmetic versus explicitly tolerated floating-point output.



## 6. C03 — Frequency counting and multiset operations

**Definition.** Track or compare how many times each value occurs. Preserve multiplicity information rather than reducing the input to distinct membership.

**Includes.** Histograms, anagram/multiset equality, inventory feasibility, multiset intersection/difference, and decisions based on a completed frequency table.

**Excludes.** A single total count without per-value multiplicity; ordinary set intersection; and frequency ranking unless a separate sorting or extremum mechanism is also implemented.

**Generate variation in:** tokens versus characters; repeated values; missing keys; count equality versus count inequality; two-input multiset operations; zero-demand cases. Use string keys when returning dictionaries.



## 7. C04 — Set operations and deduplication

**Definition.** Use distinct membership, inclusion, or set algebra to identify unique, shared, missing, or previously seen values. Multiplicity is deliberately ignored except when deciding which occurrence to retain.

**Includes.** Set union/intersection/difference, subset testing, distinct counting, and order-preserving deduplication with a seen collection.

**Excludes.** Frequency tables; adjacent-run deduplication using comparisons alone; and sorting-based deduplication without a substantive membership-based operation.

**Generate variation in:** integers versus strings; repeated and absent values; set relation versus count; stable first-occurrence outputs. If an ordered list is required, define its order without silently adding a sorting step.



## 8. C05 — Comparison sorting and order-based canonicalization

**Definition.** Establish a total or key-based order through comparisons, or use that ordering to form a canonical representation. Stable ties and multi-key priorities are part of the skill.

**Includes.** Built-in comparison sorting, explicit comparison sorts, stable key ordering, and sorting-derived signatures or canonical arrangements.

**Excludes.** Frequency counting, count/radix distribution sorts, and direct extremum scans. Calling `sorted` does not justify labeling a particular hidden sorting implementation.

**Generate variation in:** ascending/descending order; stable ties; two-key priority; strings versus records; canonical forms. Do not use input mutation unless the statement requires it.



## 9. C06 — Extremum and ranked selection

**Definition.** Select the largest/smallest values or best-scoring candidates without constructing a full ordering. Tie policies and retained candidate positions are part of the task.

**Includes.** Min/max reductions, argmin/argmax, extrema bounds, and fixed-size best-candidate state maintained by comparisons.

**Excludes.** Full sorting followed by slicing, explicit heap algorithms, and frequency computation unless the implementation also includes C03.

**Generate variation in:** minimum versus maximum; values versus positions; earliest/latest tie behavior; all-equal and negative inputs; one or two retained extrema. Keep the reference mechanism consistent with this family.



## 10. C07 — Regular expressions

**Definition.** Specify a declarative text pattern and use a regular-expression engine to validate, locate, extract, split, or rewrite matching text.

**Includes.** Character classes, quantifiers, anchors, captures, and replacement backreferences. These are detailed subskills within this selected family.

**Excludes.** Literal string methods, arbitrary manual parsers, and ordinary per-character classification without a regex.

**Generate variation in:** validation versus extraction versus rewriting; full-string versus substring matching; repeated matches; captures; no matches; ASCII classes; overlap conventions. Avoid pathological regex patterns and ambiguous matching rules.



## 11. C08 — Literal matching, segmentation, and replacement

**Definition.** Search for, count, split at, or replace exact contiguous text patterns or delimiters without regular-expression syntax.

**Includes.** Literal substring containment/counting/replacement, explicit-delimiter splitting, and simple literal boundary handling.

**Excludes.** Regex patterns, aligned per-position comparisons, and transformations that operate purely by positions.

**Generate variation in:** single- versus multi-character literals; repeated delimiters; leading/trailing empty fields; replacement strings containing punctuation; no matches; overlapping versus non-overlapping semantics, explicitly specified.



## 12. C09 — Local and aligned sequence scanning

**Definition.** Inspect corresponding, neighboring, or consistently offset positions to compare or transform relationships between their values.

**Includes.** Adjacent differences, monotonicity checks, first aligned disagreement, and common-prefix scans.

**Excludes.** Merely looping over a collection, arbitrary substring search, constructing a transpose without comparison, or computing an extremum over comparisons unless C06 also contributes.

**Generate variation in:** adjacent versus corresponding positions; empty and singleton lists; signed differences; early stopping; equal prefixes; repeated values; clear equal-length or truncation rules.



## 13. C10 — Positional sequence access and reconstruction

**Definition.** Select, reorder, group, or assemble existing elements according to positions, offsets, strides, or fixed structural rules.

**Includes.** Slicing, gathering, rotations, reversals, chunking, and reconstruction from fragments.

**Excludes.** Predicate-driven selection, sorting by values, arbitrary value transformations, and local value comparisons whose positions only support scanning.

**Generate variation in:** lists versus strings; offsets and strides; empty input; exact and incomplete final chunks; zero/full rotations; copies versus explicitly allowed mutation; multi-fragment reconstruction.



Invent one new self-contained Python function problem. No worked problems or seed programs are supplied. Use exactly the requested substantive skills. For multiple skills, integrate them into ONE coherent task: each must make a necessary contribution to the returned result, through interacting operations or meaningful intermediate data. Do not combine unrelated exercises, add dead code, or introduce a substantial unrequested algorithm. Simple iteration, arithmetic, record access, and output construction do not independently add a skill. Aim for easy-to-moderate problems that small language models can solve without extended reasoning. Prefer short reference programs, clear contracts, and ordinary edge cases over puzzles or obscure library tricks. When regex is requested, use ordinary character classes, repetition, and grouping; avoid advanced lookarounds, backreferences, pathological patterns, and ambiguous Unicode/escaping semantics. Vary substantive task behavior and input/output contracts; cosmetic renaming or changing only constants is insufficient diversity.

The question field must state every condition, input restriction, tie rule, and boundary rule needed by a solver. The constraints field must repeat or clarify those rules, not add hidden requirements. Each skill_evidence entry must contain1-3 excerpts copied VERBATIM from the final canonical_solution. Every excerpt must be contiguous and AT MOST SIX LINES, preserving indentation exactly; never paraphrase code. The signature must match the implemented public function declaration, including annotations and defaults. Use exactly three public examples and at least ten additional DISTINCT private inputs. All expected outputs must follow the stated specification. Self-check them carefully. Input mutation is forbidden. Keep raw reasoning outside the canonical program and explanation. Do not mention skill IDs, taxonomy labels, generation instructions, or source identifiers in the student question.
\end{lstlisting}

\end{document}